%% file: main.tex
\documentclass[11pt]{article}
\usepackage[a4paper,margin=1in]{geometry}
\usepackage[utf8]{inputenc}
\usepackage[T1]{fontenc}
\usepackage{lmodern}
\usepackage{amsmath,amssymb,amsthm,amsfonts}
\usepackage{mathtools}
\usepackage{booktabs}
\usepackage{physics}
\usepackage[autostyle]{csquotes}
\usepackage{capt-of}
\usepackage{xspace}
\usepackage{enumitem}
\usepackage{xcolor}
\usepackage{tikz}
\usetikzlibrary{arrows,patterns,calc,shapes,positioning,arrows.meta}
\usepackage{tikz-cd}
\usepackage{float}
\usepackage{graphicx}
\usepackage[colorlinks=true,linkcolor=blue!60!black,citecolor=blue!60!black,urlcolor=blue!60!black]{hyperref}
\usepackage[capitalise,nameinlink]{cleveref}

\newtheorem{theorem}{Theorem}
\newtheorem{lemma}[theorem]{Lemma}
\newtheorem{corollary}[theorem]{Corollary}
\newtheorem{proposition}[theorem]{Proposition}
\theoremstyle{definition}
\newtheorem{definition}[theorem]{Definition}
\newtheorem{example}[theorem]{Example}
\theoremstyle{remark}
\newtheorem{remark}[theorem]{Remark}
\newenvironment{romanenumerate}{\begin{enumerate}[label=(\roman*)]}{\end{enumerate}}
\numberwithin{equation}{section}
\newcommand{\rch}{\operatorname{rch}}
\newcommand{\vol}{\operatorname{vol}}
\newcommand{\diam}{\operatorname{diam}}
\newcommand{\R}{\mathbb{R}}

\renewcommand{\Pr}{\mathbb{P}}
\newcommand{\additivename}{Corollary}
\newcommand{\VM}{V_{\mathcal{M}}}
\newcommand{\Dir}{\mathcal{D}}
\newcommand{\stl}{\tilde s}
\newcommand{\HMx}{d+\log V}
\newcommand{\AX}{A_{X,\delta}}
\newcommand{\LX}{L_{\varepsilon,\mu,T}}
\newcommand{\hk}[1]{\mathbb{E}_{s\sim\mu}\bigl[1-e^{-s#1^2/2}\bigr]}
\newcommand{\gk}{\bigl(1-e^{-1/2}\bigr)}
\newcommand{\Es}{\mathbb{E}_{s\sim\mu}[s]}
\newcommand{\rsone}{\min\{\rch(\mathcal{M}),1\}}
\newcommand{\rss}{\min\{\rch(\mathcal{M}),\sigma\}}
\newcommand{\Lmid}{\log\bigl(1+\log\tfrac2{\lambda_0}\bigr)}
\newcommand{\gu}[1]{\langle g_i,#1\rangle}
\newcommand{\zi}{\sqrt{\stl_i}\langle g_i,u\rangle}

\title{Low-Dimensional Embeddings for Gaussian Scale-Mixture Kernels on Manifolds}
\author{Soumik Dutta\thanks{Institute of Informatics, University of Warsaw, Poland. \texttt{s.dutta2@uw.edu.pl}. Supported by the Polish NCN Opus grant no.\ 2023/51/B/ST6/02989.}
\and Kunal Dutta\thanks{Institute of Informatics, University of Warsaw, Poland. \texttt{k.dutta@uw.edu.pl}. Supported by the Polish NCN Opus grant no.\ 2023/51/B/ST6/02989.}}
\date{}

\begin{document}
\maketitle
\input{sections/abstract}

\input{sections/s1_intro}

\input{sections/s2_results}
\input{sections/s3_prelim}
\input{sections/s4_proof}
\input{sections/s5_optimality}
\input{sections/s7_applications}
\input{sections/s8_conclusion}

\bibliographystyle{plain}
\bibliography{main}
\end{document}

%% file: sections/abstract.tex
\begin{abstract}
Random Fourier features (RFF) replace a shift-invariant kernel by an explicit Euclidean embedding of low dimension. We ask how many features are needed to
preserve the kernel distance between \emph{every} pair of points of a compact $d$-dimensional submanifold $\mathcal{M}\subset\R^N$ of positive reach, up to a
factor $1\pm\varepsilon$, for Gaussian scale-mixture kernels, a class that contains the Gaussian, Cauchy, rational-quadratic and Mat\'ern kernels.

We show that the number of features is governed by the intrinsic dimension $d$ and the volume of $\mathcal{M}$ measured at the kernel scale, together with the tail of
the mixing measure; it depends neither on the ambient dimension $N$ nor on the number of points. For the Gaussian kernel, $O(\varepsilon^{-2}d)$
features suffice up to a logarithmic volume term, and the dependence on $d$ and $\varepsilon$ is tight. A finite first moment of the mixing measure is necessary
and sufficient for relative error: a finite number of features suffices for every Mat\'ern kernel with smoothness $\nu>1$, while for the Laplace
kernel ($\nu=1/2$) no number of features preserves kernel distances with relative error.

The proof chains the relative error over the chords of $\mathcal{M}$, jointly in their length and direction, and uses the manifold only through
two covering bounds, so it extends to compact sets with small chord entropy and to anisotropic kernels. As consequences, the same features approximately
preserve the persistent homology of kernel-weighted filtrations of samples of $\mathcal{M}$, kernel $k$-means costs, kernel distance matchings, nearest neighbors and
the maximum mean discrepancy.
\end{abstract}

%% file: sections/s1_intro.tex
\section{Introduction}
\label{sec:intro}

Kernels are fundamental similarity measures between pairs of points in an ambient space, and are extensively utilized in data analysis
and machine learning for capturing nonlinear relationships among data points~\cite{mercer1909xvi, smolalearning}.
A wide class of kernels induces inner products between pairs of data points in high-dimensional or infinite-dimensional feature spaces.
For positive-definite kernels, these inner products can be used to induce the notion of \emph{kernel distances} in the usual way---an inner product gives 
rise to a norm, and the distance between a pair of points is the norm of the difference vector of the two points. For many applications such as clustering, 
dimensionality reduction, and manifold learning~\cite{hofmann2008kernel, ghojogh2021reproducing}, kernel distances are more natural to use than kernel inner products.

However, directly computing kernel inner products and distances in large datasets can be computationally
prohibitive due to the complexity involved in high-dimensional computations. A popular
solution is to approximate the kernel using low-dimensional Euclidean embeddings, significantly
improving computational efficiency~\cite{liu2021random}.

For a broad class of kernels, the \emph{Random Fourier Features} (RFF) method of Rahimi and Recht~\cite{rahimi2007random} provides such
embeddings by mapping data points into a lower-dimensional Euclidean space, approximating
kernel inner products via standard dot products. Prior work~\cite{rahimi2007random, sutherland2015error}
provides refined bounds for approximating kernel function values via RFFs, enabling scalable
kernel ridge regression and SVMs. However, several applications in areas such as manifold
learning~\cite{jayasumana2015kernel}, kernel-based clustering~\cite{girolami2002mercer,dhillon2004kernel} and topological data
analysis~\cite{boissonnat2024euclidean} critically require the preservation of not only the kernel function values,
but the kernel distances between pairs of points, which is a strictly stronger geometric requirement. This requirement was
subsequently addressed by Chen and Phillips~\cite{chen2017relative,chen2026revision}, who showed that the RFF embedding
also preserves pairwise Gaussian kernel distances of any set of $n$ points up to a $(1 \pm \varepsilon)$-factor, provided the target
dimension is $O\!\left(\tfrac{\log n}{\varepsilon^2}\right)$, where $n$ is the number of data points and $\varepsilon \in (0,1)$ is the target relative error.

For Euclidean distances, the celebrated result of Johnson and
Lindenstrauss~\cite{johnson1984extensions, dasgupta2003elementary} has led to a well-developed theory of low-dimensional embeddings 
using random projections. These ideas have found
several applications in computer science such as hashing~\cite{indyk1998approximate} or clustering~\cite{boutsidis2010random} high-dimensional data,
high-dimensional topological data analysis~\cite{lotz2019persistent}, etc. In this context, an interesting line of
research has been the investigation of the case when all data points share some property such
as being on a lower-dimensional flat or manifold. This assumption, often referred to as the
manifold hypothesis~\cite{fefferman2016testing, ma2012manifold}, has been highly influential in Machine Learning, Artificial Intelligence
and several related areas. For instance, Baraniuk and
Wakin~\cite{baraniuk2009random} showed that random projections preserve all pairwise distances between an arbitrary set of points  
on a manifold, i.e.\ the target dimension becomes independent of the number of
points and only logarithmic in the ambient dimension. These bounds were later improved and generalized by
Clarkson~\cite{clarkson2008tighter} and Verma~\cite{verma2011note}, and Eftekhari and Wakin~\cite{eftekhari2015new} removed the dependence on the ambient dimension.

The emerging theory of low-dimensional embeddings for Gaussian and other kernels, initiated by Rahimi and Recht, parallels in some sense the 
development of the above random projection based ideas for Euclidean distances. Kernel distances are themselves Euclidean distances 
but in an infinite-dimensional space, so a random projection cannot be applied to them directly; 
here random features play its role.

This raises a natural question. Could the number of random features needed for kernel
distances depend on the intrinsic rather than the ambient dimension? More formally, we ask the following question.

\medskip
\noindent\textbf{Problem.} Given points lying on a submanifold $\mathcal{M} \subset \mathbb{R}^N$
having intrinsic dimension $d$ and a relative error parameter $\varepsilon \in (0,1)$, is it possible to obtain a Euclidean
embedding of the points in a space whose target dimension depends only on $d$, $\varepsilon$
and the geometry of $\mathcal{M}$, and not on the ambient dimension~$N$?
\medskip

A special case of this problem was already investigated by Chen and Phillips~\cite{chen2017relative}, when the 
points lie inside a $d$-dimensional ball in $\mathbb{R}^N$. In this case their result
implies that $t=O\bigl(\tfrac{d}{\varepsilon^{2}}\log\tfrac{d\rho}{\sigma\varepsilon\delta}\bigr)$ random features suffice for a $d$-dimensional ball of radius $\rho$, a bound 
independent of the number of points and the ambient dimension. For a general point set, it is possible to 
think of the smallest bounding ball for the data points and then apply the Chen--Phillips bound.
However, these bounds could be loose, as a manifold of low intrinsic dimensionality (e.g. a curve) could be embedded over 
all of $\mathbb{R}^N$ (see the amplitude-decaying helix below), so that the bounding ball would be full-dimensional in $\mathbb{R}^N$. Thus, it would be advantageous 
to obtain a bound on the target dimension, which does not depend on the dimensionality of the bounding ball.

We answer this question for random Fourier features of the Gaussian kernel and, more generally, of \emph{Gaussian scale mixtures}
$K(x,y)=\mathbb{E}_{s\sim\mu}e^{-s\|x-y\|^2/(2\sigma^2)}$, the radial kernels whose spectral measure is a mixture of centered Gaussians. By a theorem of
Schoenberg~\cite{schoenberg1938metric}, these are exactly the continuous radial kernels with $K(x,x)=1$ that are positive definite in every dimension, except that $\mu$ may there also have an atom at $0$, which we exclude. They include the Gaussian ($\mu$ a point mass),
the Cauchy and rational-quadratic kernels ($\mu$ a gamma law) and the Mat\'ern kernels ($\mu$ an inverse-gamma law), and their random features use the frequencies
$\sqrt s\,g/\sigma$ with $s\sim\mu$ and $g$ a standard Gaussian vector. On a compact $d$-dimensional manifold of positive reach,
$O(\mathbb{E}[s^4]\,\varepsilon^{-2}(d+\log\frac{\VM}\delta))$ sampled frequencies, plus a range term, which depends on the tail of $\mu$ and can dominate for heavy tails (where the moments are also truncated), preserve all pairwise kernel distances up to $1\pm\varepsilon$, with probability $1-\delta$,
where $\VM$ is the volume of $\mathcal{M}$ measured in $d$-balls of radius $\min\{\rch(\mathcal{M}),\sigma\}$ and $s\sim\mu$.
More generally, the same bound holds on every compact set whose chords have small covering entropy, with $\VM$ replaced by a volume parameter $V$ (Theorem~\ref{thm:intro_uniform}). With truncated moments, a finite first moment of $\mu$ is necessary and sufficient for such a bound.
The ambient dimension and the number of points do not enter at all; for the Gaussian the count is $O(\varepsilon^{-2}(d+\log\frac{\VM}\delta))$.
We also derive consequences for persistent homology, kernel $k$-means, kernel distance matching, nearest neighbor search and maximum mean discrepancy.

This paper extends our preprint~\cite{dutta2026gaussian}, which treats only the Gaussian kernel. The count proved there grows logarithmically with $N$ and, up to
logarithmic factors, quadratically with $d$. Here we remove the dependence on $N$, make the dependence on $d$ linear, and treat general scale mixtures.

Suppose the data lie on a $d$-dimensional manifold in $\mathbb{R}^N$. Applying the Gaussian-kernel bound of Chen and Phillips to an enclosing ball gives a
feature count that scales linearly with $N$, up to logarithmic factors. Can we exploit the manifold geometry? Covering the chord directions using tangent
spaces improves the ambient-dimension dependence to logarithmic if we extend the estimates using a global Lipschitz bound. Can we remove even that
logarithm? Chaining controls the changes between successive approximations to each chord. This removes the dependence on $N$ and, for the Gaussian
kernel, gives $O(\varepsilon^{-2}[d+\log(\VM/\delta)])$ frequencies. The lower bound $\Omega(d/\varepsilon^2)$ matches the dependence on $d$ and
$\varepsilon$ at constant confidence.

To illustrate the dependence on ambient dimension, consider the amplitude-decaying helix in $\mathbb{R}^N$, for even $N$, given by
\[
\frac{\bigl(j^{-3}\cos(j\theta),\,j^{-3}\sin(j\theta)\bigr)_{j=1}^{N/2}}
{\bigl(\sum_{j=1}^{N/2} j^{-6}\bigr)^{1/2}},
\qquad 0\le \theta<2\pi.
\]
This one-dimensional curve spans $\mathbb{R}^N$ affinely, yet its length and diameter are bounded above and its reach is bounded below by constants
independent of $N$ (Section~\ref{app:amp-helix}). At fixed bandwidth, its normalized volume $\VM$ is therefore bounded independently of $N$. Applying the
Chen--Phillips Gaussian-kernel bound to an enclosing ball gives a feature count with a linear $N$ factor. At the same fixed accuracy, confidence, and
bandwidth, our bound gives $O(1)$ frequencies as $N$ grows.

The main question of this paper is how far this picture extends beyond the Gaussian kernel: for which Gaussian scale mixtures does an ambient-dimension-free
count still hold, and which moments of the mixing law $\mu$ does it require?

\subsection{Related Work}
Random Fourier Features~\cite{rahimi2007random} are a standard tool for scaling kernel methods (see, e.g.,~\cite{li2019towards,gedon2023invertible}).
Rahimi and Recht showed that kernel \emph{values} are preserved up to additive error on a ball, with a count depending on $N$ and on the radius.
Chen and Phillips~\cite{chen2017relative,chen2026revision} showed that RFFs preserve Gaussian kernel \emph{distances} with relative error over a ball, with a number of features linear in the dimension of the ball, which is $N$ for a ball enclosing a set that spans $\R^N$ (Table~\ref{tab:bounds}).
Other approaches to kernel approximation include coresets for kernel density estimation~\cite{tai2020optimal}, the Gaussian sketch of Phillips and Tai~\cite{jeff2020gaussiansketch},
modified RFFs for kernel ridge regression~\cite{pmlr-v70-avron17a} (an RFF guarantee for a downstream task, through spectral approximation of the kernel matrix rather than distances), and relative-error RFF bounds for $n$ points and general shift-invariant kernels~\cite{cheng2023rff_kernel_distance},
which show that analytic kernels such as the Gaussian admit $\mathrm{poly}(\varepsilon^{-1}\log n)$ features while the Laplacian kernel does not; these bounds depend on $n$ and do not use the geometry of the data, which is what removes $n$ in our setting. Our Proposition~\ref{prop:gsm-impossible} is a continuum counterpart of their Laplacian lower bound: for every scale mixture with $\mathbb{E}s=\infty$, relative error fails on every manifold.
The Gaussian kernel also has an explicit infinite-dimensional feature vector, from the Taylor expansion of $e^{\langle x,y\rangle/\sigma^2}$, whose truncation gives deterministic features~\cite{cotter2011explicit};
coresets also exist for kernel clustering~\cite{jiang2024coresets}, and Phillips, Wang and Zheng~\cite{phillips1geometric} use the kernel distance for geometric inference.

For random \emph{linear} maps, Baraniuk and Wakin~\cite{baraniuk2009random} showed that the number of projections needed to preserve all distances on a manifold is linear in its
dimension, up to logarithmic factors in $N$, the volume, the reach and $1/\varepsilon$; Clarkson~\cite{clarkson2008tighter} and Verma~\cite{verma2011note} refined this, emphasizing extrinsic
quantities such as total curvature and reach. Eftekhari and
Wakin~\cite{eftekhari2015new} gave a bound with no dependence on~$N$, by generic chaining over the set of normalized chords,
Dirksen~\cite{dirksen2016dimensionality} extended it to subgaussian maps and removed a $\log(1/\varepsilon)$ factor, and Iwen, Schmidt and
Tavakoli~\cite{iwen2024fast} treat manifolds with boundary and fast embeddings.

Lotz~\cite{lotz2019persistent} preserves persistence modules under random projections using Gaussian width, Arya et al.~\cite{arya2021dimensionality} prove interleaving
guarantees for weighted filtrations, and Boissonnat and Dutta~\cite{boissonnat2024euclidean} showed that RFF embeddings of $n$ points preserve the persistent homology of
filtrations based on the Gaussian kernel power distance (GKPD).

Apart from flat pieces covered by the ball theorem of Chen and Phillips, no earlier bound preserves all kernel distances on a manifold with a number of features independent of the
number of points and of the ambient dimension.

%% file: sections/s2_results.tex
\section{Main results}
\label{subsec:intro_main_result}
The number of random Fourier features needed for kernel distances is governed by the geometry of the data at the kernel scale.
It is not governed by an enclosing Euclidean ball. For the Gaussian kernel, this extends the bound of~\cite{chen2017relative} from discrete points and balls to
manifolds. For general scale mixtures, it is, to our knowledge, the first relative-error guarantee for random features that does not depend on the number of points.

We first define the kernels and the meaning of $\sigma$. For a probability measure $\mu$ on $(0,\infty)$, the \emph{mixing
measure}, the kernel is $K_\sigma(x,y)=\mathbb{E}_{s\sim\mu}e^{-s\|x-y\|^2/(2\sigma^2)}$. For the Gaussian kernel, $\mu$ is the point mass at $1$ and $\sigma$ is the
bandwidth. For a general $\mu$, rescaling $s$ by $c$ and $\sigma$ by $\sqrt c$ gives the same kernel, so $\sigma$ is not yet determined. We fix it as for the Gaussian:
$K_\sigma(x,y)=e^{-1/2}$ exactly when $\|x-y\|=\sigma$. This \emph{normalization} reads
\[
\mathbb{E}_{s\sim\mu}\bigl[e^{-s/2}\bigr]=e^{-1/2},\qquad\text{and then}\qquad\mathbb{E}_{s\sim\mu}[s]\ge1\ \text{by Jensen's inequality.}
\]

Next we state the only property of the data that the bound uses. For a compact set $X\subset\R^N$, the \emph{chord directions} are the unit
vectors $(y-x)/\|y-x\|$ with $x\ne y$ in $X$; let $\Dir_X$ be their closure.

For a set $S$ with a metric and $\eta>0$, the covering number $\mathcal{N}(S,\|\cdot\|,\eta)$
is the least number of balls of radius $\eta$ that cover $S$, with $\mathcal{N}(\varnothing,\|\cdot\|,\eta):=1$.

We say that $X$ has \emph{chord entropy} $(d,V,C_0)$ at scale $\sigma$, with $d\ge1$, $V\ge e$ and
$C_0\ge1$, if for $0<\eta\le1$ the directions and the long chords of the rescaled set $X/\sigma$ satisfy
\begin{equation}
\label{eq:hyp}
\begin{gathered}
\log\mathcal{N}(\Dir_X,\|\cdot\|,\eta)\le C_0\Bigl(\log V+d\log\frac e\eta\Bigr),\\
\log\mathcal{N}\Bigl(\Bigl\{\Delta\in\tfrac{X-X}{\sigma}:\|\Delta\|\ge2\Bigr\},\|\cdot\|,\eta\Bigr)\le C_0\Bigl(\log V+d\log\frac e\eta\Bigr).
\end{gathered}
\end{equation}

The scales $s_1,\dots,s_t$ of the sampled frequencies may be unbounded, so we cut them at a level $T\ge1$. The bounds
then depend on the truncated moments
\[
m_2(T):=\mathbb{E}_{s\sim\mu}\bigl[s^2\mathbf 1\{s\le T\}\bigr],\qquad m_4(T):=\mathbb{E}_{s\sim\mu}\bigl[s^4\mathbf 1\{s\le T\}\bigr],
\]
which are finite for every $T$. There is a constant $C_\star\ge96$ depending only on $C_0$, fixed in Section~\ref{app:nfree-setup}. A number $T\ge1$ is a
\emph{cap} for $(\mu,V,\varepsilon,\delta)$ if the part of the mean scale above $T$ is small:
\begin{equation}
\label{eq:cap}
\mathbb{E}_{s\sim\mu}\bigl[s\,\mathbf 1\{s>T\}\bigr]\le\frac{\gk\,\varepsilon\,\delta}{C_\star\,(d+\log V)} .
\end{equation}

Here are caps for popular kernels, from Lemma~\ref{lem:gsm-cap}. For the Gaussian kernel, $T=1$. For the Cauchy and
rational-quadratic kernels, $T$ is of order $\log\frac{d+\log V}{\varepsilon\delta}$. For the Mat\'ern kernel with smoothness $\nu>1$, $T$ is of order
$\bigl(\frac{d+\log V}{\varepsilon\delta}\bigr)^{1/(\nu-1)}$. For the Laplace kernel, $\mathbb{E}_{s\sim\mu}[s]=\infty$ and no cap exists. In general, a cap exists exactly when
\[
\mathbb{E}_{s\sim\mu}[s]<\infty,\qquad\text{as then}\quad\mathbb{E}_{s\sim\mu}[s\mathbf 1\{s>T\}]\to0\quad(T\to\infty).
\]

The bound uses an entropy term and a $\log\log$ term. Their subscripts show what they depend on:
\[
\AX:=d+\log\frac{V}{\delta},\qquad \LX:=\log\Bigl(1+\log\frac{e\,m_2(T)\,T}{\varepsilon}\Bigr).
\]

\begin{theorem}[Uniform kernel-distance preservation for scale mixtures]
\label{thm:intro_uniform}
Let $\sigma>0$, let $X\subset\R^N$ be a compact set with chord entropy $(d,V,C_0)$ at scale $\sigma$~\eqref{eq:hyp}, and let $\mu$ be a normalized mixing measure with
$\mathbb{E}_{s\sim\mu}[s]<\infty$. Fix accuracy $\varepsilon\in(0,1)$ and confidence $\delta\in(0,1)$, and let $T$ be a cap~\eqref{eq:cap}. There is a constant $C$
depending only on $C_0$ such that, if
\begin{equation}
\begin{aligned}
t\;\ge\;C\Biggl(&\frac{1}{\varepsilon^{2}}\min\bigl\{m_4(T)\,\AX,\ m_2(T)\,(\AX+\LX)\bigr\}+\frac{T}{\varepsilon}\,(\AX+\LX)\Biggr),
\end{aligned}
\label{eq:intro_sample_complexity}
\end{equation}
then with probability at least $1-\delta$ the RFF embedding satisfies
\[
   (1-\varepsilon)\;D_{K}(p,q)^{2}\;\le\;\norm{\phi(p)-\phi(q)}^2\;\le\;(1+\varepsilon)\;D_{K}(p,q)^{2},
   \qquad\forall p,q\in X.
\]
\end{theorem}

The two terms of~\eqref{eq:intro_sample_complexity} play different roles. The $\varepsilon^{-2}$ term is the variance of one feature;
it depends on $\mu$ only through the truncated moments $m_2(T),m_4(T)$ and through $\LX$. The $\varepsilon^{-1}$ term is the range of one feature; it contains the cap $T$ itself.
A heavy tail therefore costs a larger cap, which grows with $1/\delta$; the variance term changes only through the truncated moments, which are bounded when $\mathbb{E}_{s\sim\mu}[s^4]<\infty$. For the Gaussian, $T=1$ and the bound reads
\[
t\ge C\varepsilon^{-2}\AX=C\varepsilon^{-2}\Bigl(d+\log\frac V\delta\Bigr).
\]

The theorem needs only a finite first moment, which is also necessary. A cap exists for every $\mu$ with
$\mathbb{E}_{s\sim\mu}[s]<\infty$, and the right-hand side of~\eqref{eq:intro_sample_complexity} does not involve $t$. If $\mathbb{E}_{s\sim\mu}[s]=\infty$, no number of
features works (Proposition~\ref{prop:gsm-impossible}). So, on every compact manifold of positive dimension and positive reach,
\[
\text{random Fourier features preserve all kernel distances with relative error}\iff\mathbb{E}_{s\sim\mu}[s]<\infty .
\]

We now show that manifolds satisfy the hypothesis~\eqref{eq:hyp}. Let $\mathcal{M}\subset\R^N$ be a compact $d$-dimensional submanifold
without boundary of positive reach $\rch(\mathcal{M})>0$. The reach~\cite{federer1959curvature} is the largest distance up to which every point of $\R^N$ has a unique
nearest point on $\mathcal{M}$. Every compact $\mathcal C^2$ submanifold has positive reach, and the manifolds of positive reach are exactly the $\mathcal C^{1,1}$
ones~\cite{lieutier2024positive}. The \emph{normalized volume} of $\mathcal{M}$ is its volume in $d$-balls of radius $\rss$, the reach capped at the kernel scale:
\[
\VM:=\max\Bigl\{e,\ \frac{\Gamma(d/2+1)\,\vol(\mathcal{M})}{\pi^{d/2}\,\rss^d}\Bigr\}.
\]

\begin{corollary}[Manifolds]
\label{cor:manifolds}
There is an absolute constant $C_0$ such that every compact $d$-dimensional submanifold $\mathcal{M}\subset\R^N$ without boundary of positive reach has chord entropy
$(d,\VM,C_0)$ at every scale $\sigma>0$. Hence Theorem~\ref{thm:intro_uniform} holds for $X=\mathcal{M}$ and $V=\VM$, with absolute constants $C$ and $C_\star$.
\end{corollary}
For a $\mathcal C^2$ manifold, this is Lemma~\ref{lem:nfree-cover}, applied to $\mathcal{M}/\sigma$; Remark~\ref{rem:positive-reach} extends it to every manifold of
positive reach. Other examples of sets with small chord entropy are the sets of~\cite{eftekhari2015new} and finite unions of such manifolds at positive
distance from each other, where $V$ also depends on this distance relative to $\sigma$.

\begin{corollary}[Families of kernels]
\label{cor:families}
Under the hypotheses of Theorem~\ref{thm:intro_uniform}, write $A=\AX$ and $L=\LX$. The conclusion holds if:
\begin{romanenumerate}
\item \emph{Gaussian kernel} ($\mu$ the point mass at $1$): $t\ge C\varepsilon^{-2}A$;
\item \emph{bounded mixtures} ($\mu\bigl((0,S]\bigr)=1$):
\[t\ge C\Bigl(\mathbb{E}_{s\sim\mu}[s^4]\,\varepsilon^{-2}A+S\varepsilon^{-1}\bigl(A+\log(1+\log\tfrac S\varepsilon)\bigr)\Bigr);\]
\item \emph{exponential moment} ($\mathbb{E}_{s\sim\mu}e^{cs}<\infty$ for some $c\in(0,1]$; Cauchy and rational-quadratic kernels):
\[
t\ge C\Bigl(\mathbb{E}_{s\sim\mu}[s^4]\,\varepsilon^{-2}A+\frac{A+L}{c\,\varepsilon}\log\frac{\mathbb{E}_{s\sim\mu}[e^{cs}]\,A}{c\,\varepsilon\,\delta}\Bigr);
\]
\item \emph{polynomial tail} ($\mu((u,\infty))\le C_0'u^{-\nu}$ for $u\ge1$, with $\nu>1$; Mat\'ern kernels with smoothness $\nu>1$): with $C$ replaced by a
constant depending only on $C_0$, $C_0'$ and $\nu$, the condition is
\[
t\ge C\Bigl(\frac{A+L}{\varepsilon}\Bigr)^{\frac{\nu}{\nu-1}}\delta^{-\frac1{\nu-1}}
\]
together with
\begin{align*}
t&\ge C\varepsilon^{-2}A&&\text{if }\nu>4,\\
t&\ge C\varepsilon^{-2}(A+L)&&\text{if }2<\nu\le4,\\
t&\ge C\varepsilon^{-2}(A+L)\log\frac{eA}{\varepsilon\delta}&&\text{if }\nu=2,
\end{align*}
and nothing more if $1<\nu<2$.
\end{romanenumerate}
In (iii) and (iv), $L\le C\log\bigl(1+\log\frac{A}{\varepsilon\delta}\bigr)$, with $C$ depending also on $c$ and $\mathbb{E}_{s\sim\mu}[e^{cs}]$ in (iii) and on $C_0'$
and $\nu$ in (iv). No right-hand side depends on $t$.
\end{corollary}

\begin{proof}
Each case uses Theorem~\ref{thm:intro_uniform} with the cap $T$ of Lemma~\ref{lem:gsm-cap}. As $d+\log V\le A$, these are caps. The four cases read
\[
\text{(i) }T=1,\quad\text{(ii) }T=S,\quad\text{(iii) }T\le\frac Cc\log\frac{\mathbb{E}_{s\sim\mu}[e^{cs}]A}{c\varepsilon\delta},\quad\text{(iv) }T\le C\Bigl(\frac{A}{\varepsilon\delta}\Bigr)^{1/(\nu-1)}.
\]
In (i)--(iii), $m_4(T)\le\mathbb{E}_{s\sim\mu}[s^4]$ gives the first term; in (ii) also $m_2(T)\le S^2$, so $L\le C+C\log(1+\log\frac S\varepsilon)$. In (iv), the second
term of~\eqref{eq:intro_sample_complexity} is at most
\[
C\frac{A+L}{\varepsilon}\Bigl(\frac{A}{\varepsilon\delta}\Bigr)^{1/(\nu-1)}\le C\Bigl(\frac{A+L}{\varepsilon}\Bigr)^{\nu/(\nu-1)}\delta^{-1/(\nu-1)}.
\]
For the first term in (iv), Lemma~\ref{lem:gsm-cap} bounds the truncated moments. It gives $m_4(T)\le C$ if $\nu>4$, $m_2(T)\le C$ if $2<\nu\le4$, and
$m_2(T)\le C\log T\le C\log\frac{eA}{\varepsilon\delta}$ if $\nu=2$. If $1<\nu<2$, then $m_2(T)\le CT^{2-\nu}$, and the first term is $\frac\delta A$ times the bound on the
second term:
\[
C\varepsilon^{-2}(A+L)\Bigl(\frac A{\varepsilon\delta}\Bigr)^{(2-\nu)/(\nu-1)}=\frac{\delta}{A}\cdot C\frac{A+L}{\varepsilon}\Bigl(\frac{A}{\varepsilon\delta}\Bigr)^{1/(\nu-1)}.\qedhere
\]
\end{proof}

\begin{remark}[Anisotropic kernels]
\label{rem:anisotropic}
This remark extends the theorem to kernels with a linear change of variables. For an injective linear map $A:\R^N\to\R^{N'}$, the kernel
$K_A(x,y)=\mathbb{E}_{s\sim\mu}e^{-s\|A(x-y)\|^2/2}$ has the features $\cos\langle\sqrt{s_i}A^{\top}g_i,x\rangle$, $\sin\langle\sqrt{s_i}A^{\top}g_i,x\rangle$ with
$g_i\sim\mathcal{N}(0,I_{N'})$. These are the features of the isotropic kernel at the points $Ax$. As $A\mathcal{M}$ is again a compact $d$-manifold of positive reach,
Corollary~\ref{cor:manifolds} gives the conclusion for $K_A$ on $\mathcal{M}$ with
\[
V=V_{A\mathcal{M}} .
\]
\end{remark}

We list what the theorem gives beyond the bound itself.
\begin{itemize}
\item The count depends only on $d$, $V$, the truncated moments of $\mu$, a cap $T$ (and $\sigma,\varepsilon,\delta$). The guarantee holds for
every pair of points of $X$ at once.
\begin{example}[The amplitude-decaying helix]
\label{ex:amp-helix}
For even $N$, the closed curve
\[\frac{\bigl(j^{-3}\cos(j\theta),\,j^{-3}\sin(j\theta)\bigr)_{j=1}^{N/2}}{\bigl(\sum_{j=1}^{N/2} j^{-6}\bigr)^{1/2}},\qquad 0\le\theta<2\pi,\]
spans $\R^N$ affinely. Its length and diameter are bounded above, and its reach is bounded below, by constants independent of $N$ (Section~\ref{app:amp-helix}). With
$\sigma=1$, its normalized volume $\VM$ is therefore bounded independently of $N$. So Corollary~\ref{cor:manifolds} gives $O_\mu(1)$ frequencies at fixed
$\varepsilon$ and $\delta$ as $N$ grows, while the Chen--Phillips bound for an enclosing ball has a linear factor $N$.
\end{example}
\item For every mixture with $\mathbb{E}_{s\sim\mu}[s^4]<\infty$ and every $d$-manifold, $\Omega\bigl(\frac d{\varepsilon^2}\cdot\frac{\mathbb{E}_{s\sim\mu}[s^2]}{(\mathbb{E}_{s\sim\mu}[s])^2}\bigr)$ frequencies are
necessary (Theorem~\ref{thm:body-lower}). When $\log\VM=O(d)$, and $\delta$ and $\mu$ are fixed with a bounded cap, Corollary~\ref{cor:manifolds} gives $O(d/\varepsilon^2)$.
So the count is tight up to a factor depending on~$\mu$.
\item If $\mathbb{E}_{s\sim\mu}[s]=\infty$, as for the Laplace kernel and the Mat\'ern kernels with $\nu\le1$, then
$\|\phi(x)-\phi(y)\|^2/D_K(x,y)^2\to0$ as $y\to x$ for every draw of the features (Proposition~\ref{prop:gsm-impossible}). If $\mathbb{E}_{s\sim\mu}[s]<\infty$, a cap
exists and Theorem~\ref{thm:intro_uniform} applies; Corollary~\ref{cor:families}(iv) makes it explicit for every Mat\'ern kernel with $\nu>1$.
\end{itemize}

\begin{theorem}[Lower bound]
\label{thm:body-lower}
Let $\mu$ be a normalized mixing measure with $\mathbb{E}_{s\sim\mu}[s^4]<\infty$. For every $d$-dimensional $\mathcal C^1$ submanifold $\mathcal{M}\subset\R^N$ with $d\ge1$,
every $\sigma>0$ and $\varepsilon\in(0,1)$, if
\[
t<\frac{d+1}{2\varepsilon^2}\cdot\frac{\mathbb{E}_{s\sim\mu}[s^2]}{(\mathbb{E}_{s\sim\mu}[s])^2},
\]
the conclusion of Theorem~\ref{thm:intro_uniform} on $\mathcal{M}$ fails with probability at least
$(\mathbb{E}_{s\sim\mu}[s^2])^2/(860\,\mathbb{E}_{s\sim\mu}[s^4])$.
\end{theorem}

The theorem also gives additive accuracy for the kernel values themselves. Since $\phi(x)$ has norm $1$ and $D_K^2\le2$,
\[
|K_\sigma(p,q)-\langle\phi(p),\phi(q)\rangle|=\tfrac12\bigl|D_K(p,q)^2-\|\phi(p)-\phi(q)\|^2\bigr|\le\tfrac12\varepsilon D_K(p,q)^2\le\varepsilon .
\]

\begin{corollary}[Uniform additive error bound for kernel values]
\label{thm:additive_uniform}
Under the hypotheses of Theorem~\ref{thm:intro_uniform} (with the same condition on $t$), with probability at least $1-\delta$,
$\sup_{p,q\in X}|K_{\sigma}(p,q)-\langle\phi(p),\phi(q)\rangle|\le\varepsilon$ (proof in Section~\ref{app:nfree-glue}).
\end{corollary}

We next state the consequence for persistent homology. Kernel distances to measures give a framework for geometric inference
from kernel density estimates~\cite{phillips1geometric}. For a finite sample $P\subset X$, the kernel weights define weighted filtrations, and we show that the RFF
embedding approximately preserves their persistence. The interleaving constant depends on the kernel centroid of $P$ in the reproducing kernel Hilbert space
$\mathcal{H}$ of $K_\sigma$, with canonical feature map $\psi$:
\[
\mu_P := \frac{1}{|P|}\sum_{y\in P}\psi(y).
\]

The filtrations are built from weighted point sets in $\mathcal{H}$ and in $\R^{2t}$. The weights $w$ and $\widehat w$ are the kernel
weights and their RFF estimates (Definition~\ref{def:kernel-weights-avg}); the weights are recomputed in the image:
\[
\widehat P:=\{(\psi(p),w(p)):p\in P\}\subset\mathcal{H}\times\R,\qquad \widehat{\phi(P)}:=\{(\phi(p),\widehat w(p)):p\in P\}\subset\R^{2t}\times\R .
\]

\begin{theorem}[Weighted Čech/Rips interleaving]
\label{thm:intro_interleaving}
Under the same setting as Theorem~\ref{thm:intro_uniform}, let $P\subset X$ be a finite set of at least two distinct points with
$\varepsilon\frac{3+\|\mu_P\|}{1-\|\mu_P\|}\le\frac12$. Then, with probability at least $1-\delta$:
\begin{enumerate}
\item the weighted \v{C}ech filtrations $\check{C}_\alpha(\widehat{P})$ and $\check{C}_\alpha\bigl(\widehat{\phi(P)}\bigr)$ are
$\bigl(1\pm\varepsilon\frac{3+\|\mu_P\|}{1-\|\mu_P\|}\bigr)$-interleaved;
\item consequently, the corresponding weighted Rips filtrations (the flag complexes of their 1-skeletons)
$VR_\alpha(\widehat{P})$ and $VR_\alpha\bigl(\widehat{\phi(P)}\bigr)$ are also $\bigl(1\pm\varepsilon\frac{3+\|\mu_P\|}{1-\|\mu_P\|}\bigr)$-interleaved.
\end{enumerate}
\end{theorem}
The proof is in Section~\ref{sec:approx-persistent-modules}. It uses the kernel only through Theorem~\ref{thm:intro_uniform} and the convexity of
$v\mapsto\mathbb{E}_{s\sim\mu}e^{-sv/2}$, which holds for every scale mixture. The event is that of Theorem~\ref{thm:intro_uniform}, so the conclusion holds for every
finite $P\subset X$ at once. The factor in the interleaving satisfies
\[
\frac{3+\|\mu_P\|}{1-\|\mu_P\|}\le\frac{3}{(1-\|\mu_P\|)^2}.
\]

The same features preserve several other kernel quantities (Section~\ref{subsec:applications}). These are the kernel $k$-means cost
of every partition, the cost of every matching with kernel-distance costs, and kernel nearest neighbors, all up to $1\pm O(\varepsilon)$. The squared maximum mean
discrepancy between all pairs of measures on $X$ is preserved up to an additive $4\varepsilon$.

\begin{table}[H]
\centering\scriptsize\setlength{\tabcolsep}{2.5pt}
\begin{tabular}{@{}llll@{}}
\toprule
Result & Points & Kernel, guarantee & Frequencies $t$\\
\midrule
Rahimi--Recht~\cite{rahimi2007random} & compact set in $\R^N$ & shift-invariant, additive & $O(\tfrac{N}{\varepsilon^2}\log\tfrac{\diam}{\varepsilon\delta})$${}^{*}$\\
Chen--Phillips~\cite{chen2017relative,chen2026revision} & $k$-dim.\ ball of radius $\rho$ & Gaussian, relative, $D_K$ & $O(\tfrac{k}{\varepsilon^2}\log\tfrac{k\rho}{\sigma\varepsilon\delta})$\\
Cheng et al.~\cite{cheng2023rff_kernel_distance} & $n$ points & analytic shift-invariant, relative, $D_K$ & $\mathrm{poly}(\varepsilon^{-1}\log\tfrac n\delta)$\\
Corollary~\ref{cor:manifolds}, Gaussian & $d$-manifold in $\R^N$ & Gaussian, relative, $D_K$ & $O(\tfrac{1}{\varepsilon^2}(d+\log\tfrac{\VM}\delta))$\\
Theorem~\ref{thm:intro_uniform} & compact set in $\R^N$ & scale mixture, relative, $D_K$ & bound~\eqref{eq:intro_sample_complexity}\\
\bottomrule
\end{tabular}
\caption{Random Fourier features: prior bounds and ours, as the number $t$ of frequencies; the RFF dimension is $2t$. Logarithms are understood to be at least $1$. ${}^{*}$The logarithm also contains the square root of the second moment of the spectral measure.}
\label{tab:bounds}
\end{table}

\subsection{Proof strategy and novelty}
\label{subsec:difficulties}
For the Gaussian kernel, the proof uses chaining over the chords $\Delta=y-x$, each
written as a length $\lambda$ and a direction $u$. The errors of nearby chords are strongly correlated; chaining exploits this, while a union bound over a net does
not. At a fixed length, a small change of direction gives a small change of the relative error, with high probability. The same holds for a small change of
log-length. So we chain over both coordinates (Lemma~\ref{lem:body-medium}), and the bound has no explicit dependence on~$N$:
\[
\sup_{\Delta}|Z(\Delta)|\le\varepsilon\quad\text{once}\quad t\ge C\varepsilon^{-2}\Bigl(d+\log\frac V\delta\Bigr).
\]

The first new difficulty for a scale mixture is that the frequency $\sqrt{s_i}\,g_i/\sigma$ is not sub-Gaussian unless $\mu$ is bounded.
Then the increments of the error are not sub-exponential, and Bernstein's inequality does not apply as stated. We split the features at a level $T$. Those with
$s_i\le T$ form a process built from $\stl_i=s_i\mathbf 1\{s_i\le T\}$. Its increments satisfy Bernstein's moment condition with a \emph{variance} governed by $m_2(T)$
or $m_4(T)$, and a \emph{range} governed by $T$. In mixed-tail chaining these enter the bound as
\[
\underbrace{\varepsilon^{-2}\cdot\text{variance}}_{\text{variance term}}+\underbrace{\varepsilon^{-1}\cdot\text{range}}_{\text{range term}},
\]
so the cap stays out of the variance term.

Next we explain why the features with $s_i>T$ need no event of the form $\{\max_is_i\le T\}$. They are not removed. Each
of them contributes at most a constant times $1+s_i\sup_u\langle g_i,u\rangle^2$ to the relative error, uniformly over all chords. By Markov's inequality, their total is
small once the part of the mean scale above $T$ is small, which is the cap condition~\eqref{eq:cap}. This argument does not involve $t$, so neither does the cap:
\[
\Pr\Bigl(\sup_\Delta Z_>(\Delta)>\tfrac\varepsilon6\Bigr)\le\frac\delta8\qquad\text{(see~\eqref{eq:tail})}.
\]

The second difficulty is that the relative error is a ratio, whose denominator depends on $\mu$. Near the origin, the
kernel distance behaves like $\mathbb{E}_{s\sim\mu}[s]\,\|\Delta\|^2$, and differentiating it in the length would bring extra moments into the increments. Instead, for
chords $\Delta=\lambda u$ of length at most $2$, we chain the numerators, whose denominator $\lambda^2$ is deterministic. We divide by the kernel distance only at the
end, which costs an absolute constant. The chained numerators are
\[
\frac{1-\cos\bigl(\lambda\sqrt{\stl_i}\langle g_i,u\rangle\bigr)}{\lambda^2}.
\]

At length $0$, these numerators average to a quadratic process. We control it by mixed-tail chaining over the directions, instead of
the matrix deviation inequality used for Gaussian rows. The same process gives the averages needed for the Taylor remainder of very short chords. The quadratic
process is
\[
\frac1{2t}\sum_{i=1}^t\stl_i\langle g_i,u\rangle^2,\qquad u\in\Dir_X.
\]

\begin{figure}[ht]
\centering
\begin{tikzpicture}[scale=1.15,>=Stealth]
\draw[gray,thick] (0,0) ellipse (3.3 and 1.25);
\node[gray] at (3.25,1.15) {\scriptsize index set};
\foreach \p in {(-0.2,-0.75),(0.6,0.55),(-2.0,0.45),(1.6,-0.7)} \fill[black!60] \p circle (1.6pt);
\foreach \p in {(-2.5,-0.2),(-1.0,0.85),(-1.0,-0.8),(0.0,0.2),(0.9,-0.95),(1.9,0.35),(2.6,-0.4),(-1.9,-0.7),(1.2,0.95)} \fill[black!45] \p circle (1.1pt);
\fill (-1.5,-0.15) circle (2.2pt);
\fill[red] (2.35,-0.05) circle (1.3pt);
\draw[->,thick,blue] (-1.5,-0.15) -- (0.55,0.53) node[midway,below right] {\scriptsize$\approx1$};
\draw[->,thick,blue] (0.65,0.54) -- (1.85,0.36) node[midway,below] {\scriptsize$\approx\frac12$};
\draw[->,thick,blue] (1.92,0.31) -- (2.32,-0.02);
\node[anchor=west] at (3.6,0.55) {\scriptsize large dot: base point};
\node[anchor=west] at (3.6,0.15) {\scriptsize medium dots: net at scale $1$};
\node[anchor=west] at (3.6,-0.25) {\scriptsize small dots: net at scale $\frac12$};
\end{tikzpicture}
\caption{Chaining. Nested nets of an index set at scales $1,\frac12,\frac14,\dots$. A point (red) is joined to the base point by a chain through its nearest points in
the successive nets; the $k$th link has length about $2^{-k}$. A union bound over the links at each scale, each controlled by the tail bound of its increment, and a sum
over the scales bound the supremum of the process minus its value at the base point.}
\label{fig:chaining}
\end{figure}
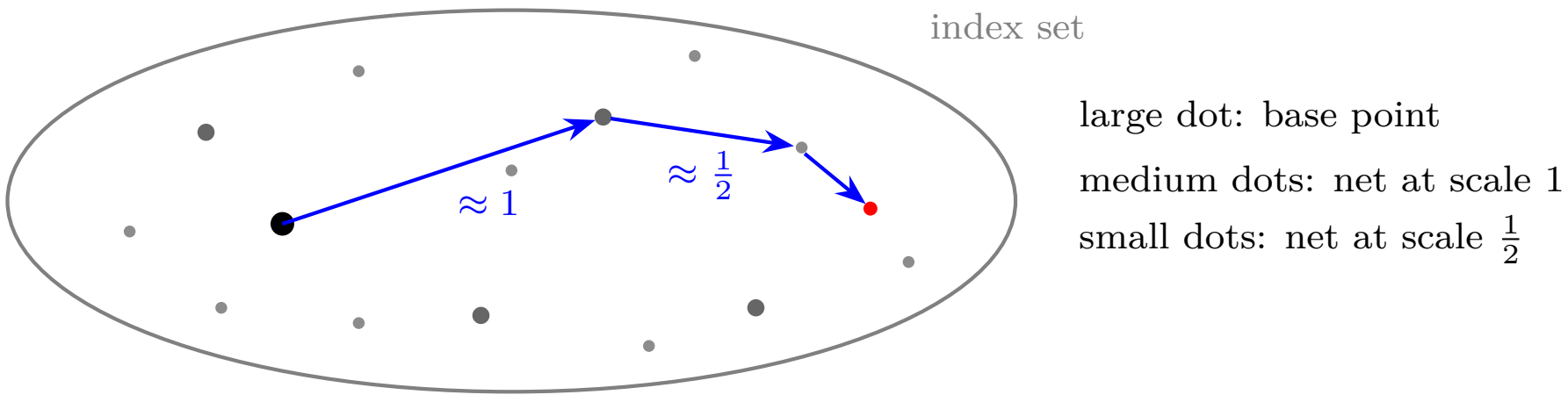

We split the chords into very short, medium and long
ones. The covering hypothesis~\eqref{eq:hyp} gives the chaining functionals of the directions and of the long chords. Very short chords reduce to the quadratic
process by a Taylor expansion. Medium chords are chained jointly over log-length and direction. Long chords are chained through the absolute kernel error, whose
denominator is bounded below. Finally, we bound the features above the cap and solve for~$t$.

\label{subsec:roadmap}
Section~\ref{sec:body-prelims} collects preliminaries on scale mixtures, caps, manifold geometry and chaining. Section~\ref{subsec:proof_overview} proves
Theorem~\ref{thm:intro_uniform} and Corollary~\ref{cor:manifolds}. Section~\ref{app:optimality} proves the lower bound and the necessity of a finite first moment,
and works out the amplitude-decaying helix. Section~\ref{subsec:applications} proves the persistence result and the other
applications, and Section~\ref{subsec:discussion} concludes.

%% file: sections/s3_prelim.tex
\section{Preliminaries}
\label{sec:body-prelims}
We define scale-mixture kernels, their random features and kernel distances, the caps, the reach and the filtrations. It also recalls the chaining bounds
used in the proof.

We recall the kernels of Section~\ref{subsec:intro_main_result}. For a probability measure $\mu$ on $(0,\infty)$, the
\emph{mixing measure}, the kernel is
\begin{equation}\label{eq:gaussian-kernel}
  K_\sigma(x,y)=\mathbb{E}_{s\sim\mu}\Bigl[e^{-s\|x-y\|^2/(2\sigma^2)}\Bigr],\qquad x,y\in\R^N.
\end{equation}
As $\mu(\{0\})=0$, $K_\sigma(x,y)$ decreases strictly from $1$ to $0$ as $\|x-y\|$ grows. So $\sigma$ is fixed by asking $K_\sigma(x,y)=e^{-1/2}$ exactly when
$\|x-y\|=\sigma$, as for the Gaussian. This is the \emph{normalization}
\begin{equation}\label{eq:gsm-normalisation}
\mathbb{E}_{s\sim\mu}\bigl[e^{-s/2}\bigr]=e^{-1/2}.
\end{equation} By Jensen's inequality,
$e^{-1/2}=\mathbb{E}_{s\sim\mu}e^{-s/2}\ge e^{-\Es/2}$, so $\Es\ge1$.

Next we recall the random features. Every $K_\sigma$ is positive-definite, being an average of Gaussian kernels. So
$K_\sigma(x,y)=\langle\psi(x),\psi(y)\rangle_{\mathcal{H}}$ in a reproducing kernel Hilbert space $\mathcal{H}$ with canonical feature map $\psi$. Its spectral measure is
the Gaussian mixture $\int\mathcal{N}(0,s\sigma^{-2}I_N)\,d\mu(s)$: for $s\sim\mu$ and an independent $g\sim\mathcal{N}(0,I_N)$,
\begin{equation}\label{eq:bochner}
  K_\sigma(x,y)=\mathbb{E}\cos\bigl\langle\sqrt s\,g/\sigma,\,x-y\bigr\rangle .
\end{equation}
Drawing $t$ i.i.d.\ pairs $(s_i,g_i)$, that is, the frequencies $\sqrt{s_i}\,g_i/\sigma$, gives the feature map
\begin{equation}\label{eq:rff-map}
\begin{aligned}
  \phi(x) = \tfrac{1}{\sqrt{t}}\bigl[&\cos(\langle\sqrt{s_{1}}\,g_{1},x\rangle/\sigma),\,\sin(\langle\sqrt{s_{1}}\,g_{1},x\rangle/\sigma),\,\ldots,\\
  &\cos(\langle\sqrt{s_{t}}\,g_{t},x\rangle/\sigma),\,\sin(\langle\sqrt{s_{t}}\,g_{t},x\rangle/\sigma)\bigr]^{\!\top}\in\mathbb{R}^{2t},
\end{aligned}
\end{equation}
and $\langle\phi(x),\phi(y)\rangle$ is an unbiased estimate of $K_\sigma(x,y)$.

The kernel distance is the RKHS distance between feature vectors. It depends only on $x-y$, and its random-feature version
$\|\phi(x)-\phi(y)\|^2=2\bigl(1-\langle\phi(x),\phi(y)\rangle\bigr)$ has mean $D_K(x,y)^2$:
\[
D_K(x,y):=\|\psi(x)-\psi(y)\|_{\mathcal{H}},\qquad D_K(x,y)^2=2\bigl(1-K_\sigma(x,y)\bigr)=2\,\mathbb{E}_{s\sim\mu}\bigl[1-e^{-s\|x-y\|^2/(2\sigma^2)}\bigr].
\]
The next lemma collects the properties of half the squared kernel distance at normalized length $\lambda$, that is, of $\hk\lambda$, that the proofs use.

\begin{lemma}[The kernel profile]
\label{lem:gsm-h}
Let $\mu$ be a normalized mixing measure. Then:
\begin{romanenumerate}
\item for $0<\lambda\le1$, $\hk\lambda\ge\gk\lambda^2$;
\item for $0<\lambda\le2$, $\hk\lambda\ge\gk\lambda^2/4$;
\item for $\lambda\ge1$, $\hk\lambda\ge\gk$;
\item for $\lambda>0$, $\hk\lambda\le\Es\,\lambda^2/2$;
\item as $\lambda\to0$, $\hk\lambda/\lambda^2\to\Es/2$, also when $\Es=\infty$.
\end{romanenumerate}
\end{lemma}

\begin{proof}
For fixed $s$, $(1-e^{-s\lambda^2/2})/\lambda^2$ is nonincreasing in $\lambda>0$. So for $\lambda\le1$, $1-e^{-s\lambda^2/2}\ge\lambda^2(1-e^{-s/2})$; averaging over $s$
and using the normalization gives (i). As $\hk\lambda$ increases in $\lambda$, it is at least its value $\gk$ at $\lambda=1$ for $\lambda\ge1$, which is (iii); and
$\gk\ge\gk\lambda^2/4$ on $[1,2]$, which with (i) gives (ii). Item (iv) follows from $1-e^{-s\lambda^2/2}\le s\lambda^2/2$. For (v), $(1-e^{-s\lambda^2/2})/\lambda^2$
increases to $s/2$ as $\lambda\downarrow0$, so monotone convergence gives
\[
\lim_{\lambda\to0}\frac{\hk\lambda}{\lambda^2}=\mathbb{E}_{s\sim\mu}\Bigl[\frac s2\Bigr]=\frac{\Es}2 .\qedhere
\]
\end{proof}

For $T\ge1$ let $\stl_i:=s_i\mathbf 1\{s_i\le T\}$. The proof splits the features into those with
$s_i\le T$, which form a process built from the $\stl_i$, and those with $s_i>T$, which are controlled by the cap condition~\eqref{eq:cap}
(Section~\ref{app:nfree-glue}). As $C_\star\ge96$, $\delta<1$ and $d+\log V\ge1$, a cap also satisfies
\[
\mathbb{E}_{s\sim\mu}[s\mathbf 1\{s>T\}]\le\gk\varepsilon/12 .
\]

Next we compare the truncated moments with each other. The proof uses $\mu$ only through the cap, $\Es$, and
$m_2(T)=\mathbb{E}\stl_i^2$, $m_4(T)=\mathbb{E}\stl_i^4$. They satisfy $m_2(T)\le T^2$ and $m_4(T)\le T^4$, so they are finite for every $T$. For a cap,
$\mathbb{E}\stl_i\ge\Es-\gk\varepsilon/12\ge\frac{23}{24}\Es\ge\frac{23}{24}$, as $1-e^{-1/2}<\frac12$ and $\Es\ge1$. By Jensen's inequality, $m_2(T)\ge(\frac{23}{24})^2$
and $m_4(T)\ge m_2(T)^2$; so $\mathbb{E}\stl_i\le\frac{24}{23}m_2(T)$ and $m_2(T)\le(\frac{24}{23})^2m_4(T)$. Therefore
\begin{equation}\label{eq:trunc-order}
\Es\le\tfrac{24}{23}\,\mathbb{E}\stl_i\le\bigl(\tfrac{24}{23}\bigr)^2m_2(T)\le\bigl(\tfrac{24}{23}\bigr)^4m_4(T).
\end{equation}

\begin{lemma}[Caps for three families]
\label{lem:gsm-cap}
Let $\mu$ be a normalized mixing measure and write $H:=d+\log V$. In each case below, $\mathbb{E}_{s\sim\mu}[s\mathbf 1\{s>T\}]\le\gk\varepsilon\delta/(C_\star H)$, so $T$ is a
cap~\eqref{eq:cap}.
\begin{romanenumerate}
\item \emph{Bounded scales} ($\mu((0,S])=1$, so $S\ge1$): $T=S$.
\item \emph{Exponential moment} ($\mathbb{E}_{s\sim\mu}e^{cs}<\infty$ for some $c\in(0,1]$, so $\mathbb{E}_{s\sim\mu}e^{cs}\ge e^c$):
\[
T:=\max\Bigl\{1,\ \frac2c\log\frac{2C_\star H\,\mathbb{E}_{s\sim\mu}[e^{cs}]}{c\gk\varepsilon\delta}\Bigr\}.
\]
\item \emph{Polynomial tail} ($\mu((u,\infty))\le C_0'u^{-\nu}$ for $u\ge1$, with $\nu>1$):
\[
T:=\max\Bigl\{1,\ \Bigl(\frac{C_\star C_0'\nu H}{(\nu-1)\gk\varepsilon\delta}\Bigr)^{1/(\nu-1)}\Bigr\}.
\]
\end{romanenumerate}
None of these depends on the number $t$ of features. Moreover, in case (iii), for $T\ge1$,
\begin{align*}
m_2(T)&\le1+2C_0'\int_1^Tu^{1-\nu}\,du\le\begin{cases}1+\frac{2C_0'}{\nu-2}&(\nu>2),\\ 1+2C_0'\log T&(\nu=2),\\ 1+\frac{2C_0'}{2-\nu}T^{2-\nu}&(\nu<2),\end{cases}\\
m_4(T)&\le1+4C_0'\int_1^Tu^{3-\nu}\,du\le\begin{cases}1+\frac{4C_0'}{\nu-4}&(\nu>4),\\ 1+4C_0'\log T&(\nu=4),\\ 1+\frac{4C_0'}{4-\nu}T^{4-\nu}&(\nu<4).\end{cases}
\end{align*}
\end{lemma}

\begin{proof}
Case (i) is clear, as $\mathbb{E}_{s\sim\mu}[s\mathbf 1\{s>S\}]=0$. In case (ii), the choice of $T$ gives $e^{-cT/2}\le\frac{c\gk\varepsilon\delta}{2C_\star H\,\mathbb{E}[e^{cs}]}$.
Since $s\le\frac2ce^{cs/2}$, and $e^{cs/2}\le e^{cs}e^{-cT/2}$ on $\{s>T\}$,
\[
\mathbb{E}_{s\sim\mu}[s\mathbf 1\{s>T\}]\le\tfrac2c\,\mathbb{E}_{s\sim\mu}[e^{cs}]\,e^{-cT/2}\le\gk\varepsilon\delta/(C_\star H).
\]
In case (iii), $\mathbb{E}_{s\sim\mu}[s\mathbf 1\{s>T\}]=T\mu((T,\infty))+\int_T^\infty\mu((u,\infty))\,du\le C_0'T^{1-\nu}\frac{\nu}{\nu-1}\le\gk\varepsilon\delta/(C_\star H)$.
For the truncated moments, $m_2(T)\le\mathbb{E}\min\{s,T\}^2=\int_0^T2u\,\mu((u,\infty))\,du$; bound the integrand by $2u$ on $[0,1]$ and by $2C_0'u^{1-\nu}$ on $[1,T]$.
The same argument bounds $m_4(T)$:
\[
m_4(T)\le\mathbb{E}\min\{s,T\}^4=\int_0^T4u^3\mu((u,\infty))\,du .\qedhere
\]
\end{proof}

The families of Lemma~\ref{lem:gsm-cap} are popular kernels; we identify them before the normalization rescales $s$ (and hence $c$,
$\mathbb{E}_{s\sim\mu}[e^{cs}]$ and $C_0'$). For the Cauchy kernel $(1+\|x-y\|^2)^{-1}$, $s$ is exponential; for the rational-quadratic kernel
$(1+\|x-y\|^2/(2a))^{-a}$, $s$ is gamma with shape $a$; both are case (ii). For the Mat\'ern kernel with smoothness $\nu$, $s$ is inverse-gamma with shape $\nu$. For $\nu>1$ this is
case (iii) with the same $\nu$; for $\nu\le1$, $\Es=\infty$ and no cap exists. For it,
\[
\mathbb{E}_{s\sim\mu}[s]<\infty\iff\nu>1,\qquad\mathbb{E}_{s\sim\mu}[s^2]<\infty\iff\nu>2,\qquad\mathbb{E}_{s\sim\mu}[s^4]<\infty\iff\nu>4 .
\]

The \emph{reach} $\rch(\mathcal{M})$ of a closed set $\mathcal{M}\subset\R^N$~\cite{federer1959curvature} is the largest $r\ge0$
such that every $x\in\R^N$ with $\operatorname{dist}(x,\mathcal{M})<r$ has a unique nearest point in $\mathcal{M}$. For a $\mathcal C^2$ manifold, positive reach bounds the
curvature by $1/\rch(\mathcal{M})$. A short chord is close to the tangent space $T_p\mathcal{M}$ at its endpoint (Lemma~\ref{lem:distance_tangent_space}):
\[
\operatorname{dist}\bigl(q-p,\,T_p\mathcal{M}\bigr)\le\frac{\|q-p\|^2}{2\rch(\mathcal{M})}\qquad\bigl(\|q-p\|<\rch(\mathcal{M})\bigr).
\]
All symbols are collected in Table~\ref{tab:symbols}.

Two filtrations, indexed by $\alpha>0$, are \emph{$(1\pm\varepsilon)$-interleaved} if each one at $\alpha$ is contained in the other at
$(1+\varepsilon)\alpha$, for all $\alpha>0$. Reindexing by $\log\alpha$ makes this an additive $\log(1+\varepsilon)$-interleaving. So by the Stability
Theorem~\cite{cohen2005stability}, the persistence diagrams $\mathrm{Dgm}_1,\mathrm{Dgm}_2$ on a logarithmic scale satisfy
\[
d_B\bigl(\mathrm{Dgm}_1,\mathrm{Dgm}_2\bigr)\le\log(1+\varepsilon).
\]

\subsection{Kernel weights and weighted \v{C}ech complexes}
\label{subsec:kernel_rff}
\label{subsec:gkpd}
We define the kernel weights and the weighted \v{C}ech complexes used in Section~\ref{sec:approx-persistent-modules}.

\begin{definition}[Kernel weight]
\label{def:kernel-weights-avg}
For a finite set $P\subset\R^N$ with kernel centroid $\mu_P=\frac1{|P|}\sum_{y\in P}\psi(y)$, the kernel weight of $p\in P$ is
\[
w(p)=-\Bigl(\frac{1}{|P|}\sum_{y\in P}D_K(p,y)^2-\frac{1}{2|P|^2}\sum_{x,y\in P}D_K(x,y)^2\Bigr)=-\|\psi(p)-\mu_P\|^2\le0 .
\]
Its RFF estimate $\widehat w(p)$ is the same expression with $\|\phi(p)-\phi(y)\|^2$ in place of $D_K(p,y)^2$, that is, $-\|\phi(p)-\frac1{|P|}\sum_{y\in P}\phi(y)\|^2$.
The kernel power distance of~\cite{phillips1geometric} is the minimum over $p\in P$ of $D_K(x,p)^2-w(p)$.
\end{definition}

For a weighted simplex $\widehat S=\{(\psi(p_j),w(p_j))\}\subseteq\widehat P$, the squared radius is the smallest power distance
\[
\mathrm{rad}^2(\widehat S):=\min_{x\in\mathcal H}\max_j\bigl(\|x-\psi(p_j)\|_{\mathcal H}^2-w(p_j)\bigr),
\]
and $\widehat S\in\check{C}_\alpha(\widehat P)$ if and only if $\mathrm{rad}^2(\widehat S)\le\alpha^2$. In $\mathbb{R}^{2t}$ the same formula is used with $\phi$ in place of
$\psi$ and the weights $\widehat w$. These are the power-distance filtrations of the weighted points in $\mathcal{H}$ and in $\R^{2t}$, as
in~\cite{boissonnat2024euclidean}; they are not the sublevel-set filtrations of the kernel power distance on~$\R^N$. The weighted Rips filtration $VR_\alpha$ is the
flag complex of the 1-skeleton of $\check C_\alpha$.

\subsection{Manifold geometry}
\label{subsec:manifold-net}
We give the net bound and the tangent-space estimates used in the covering lemma. A finite subset of $\mathcal{M}$ is an \emph{$r$-net} if every point of
$\mathcal{M}$ is within distance $r$ of one of its points. The following net bound adapts~\cite{niyogi2008finding}.

\begin{lemma}[Deterministic net size bound]
\label{prop:manifold-net}
Let $\mathcal{M}\subset\mathbb{R}^N$ be a compact $d$-dimensional manifold without boundary with reach $\rch(\mathcal{M})>0$. For every $0<r<\rch(\mathcal{M})/4$,
$\mathcal{M}$ has an $r$-net with at most
\[
\frac{\Gamma(d/2+1)\,\vol(\mathcal{M})}{\pi^{d/2}\,(2r/5)^d}
\]
points, that is, at most the volume of $\mathcal{M}$ in units of $d$-balls of radius $2r/5$.
\end{lemma}

\begin{proof}
A maximal separated set is a net, and the balls around its points are disjoint; a lower bound on the volume of each ball bounds their number. Take a maximal
strictly $r$-separated subset of $\mathcal{M}$. By maximality it is an $r$-net, and the intersections of $\mathcal{M}$ with the ambient balls of radius $r/2$ around its points are
disjoint. By~\cite[Lemma~5.3]{niyogi2008finding}, the intersection of $\mathcal{M}$ with an ambient ball of radius $r/2<\rch(\mathcal{M})/8$ centered on $\mathcal{M}$ has
volume at least $\cos^d\bigl(\arcsin\frac{r/2}{2\rch(\mathcal{M})}\bigr)$ times that of a $d$-ball of radius $r/2$, and $\cos(\arcsin\frac1{16})>\frac45$, so each has
volume larger than that of a $d$-ball of radius $2r/5$.
\end{proof}

The next lemma states that a short chord is nearly tangent to $\mathcal{M}$, quantitatively in terms of the reach.

\begin{lemma}[Tangent space approximation~\cite{boissonnat2019reach}; both items go back to Federer~\cite{federer1959curvature}, Theorems~4.8(7) and~4.18]
\label{lem:distance_tangent_space}
Let $\mathcal{M}\subset\mathbb{R}^N$ be a manifold with reach $\rch(\mathcal{M})$, and let $p,q\in\mathcal{M}$ with $\|p-q\|<\rch(\mathcal{M})$. Then
\begin{enumerate}
\item the sine of the angle between the chord $q-p$ and the tangent space of $\mathcal{M}$ at $p$ is at most $\|p-q\|/(2\rch(\mathcal{M}))$;
\item the distance from $q-p$ to that tangent space is at most $\|p-q\|^2/(2\rch(\mathcal{M}))$.
\end{enumerate}
\end{lemma}

\subsection{Chaining}
\label{subsec:chaining}
We recall the tools used to bound the supremum of a random process over an infinite index set, here a set of chords. A union bound over one net needs a
Lipschitz bound for the process between net points, and for RFF such a bound depends on $N$. It also ignores that the errors at nearby chords are correlated.
Chaining uses this correlation: it needs only tail bounds for the increments, which it applies along chains of nets at all scales.

For independent centered random variables whose $p$th absolute moments are at most $\frac{p!}2\,v\,b^{p-2}$ for all $p\ge2$ (\emph{Bernstein's moment
condition} with \emph{variance} $v$ and \emph{range} $b$), Bernstein's inequality~\cite[Theorem~2.10]{boucheron2013concentration} states that, for $\xi\ge0$, with
probability at least $1-2e^{-\xi}$, the average of $t$ such variables is at most
\begin{equation}\label{eq:bernstein}
C\Bigl(\sqrt{\frac{v\xi}{t}}+\frac{b\xi}{t}\Bigr)
\end{equation}
in absolute value.

For a set with a semi-metric, the covering number $\mathcal{N}(\cdot,\cdot,\eta)$ is the least number of balls of radius $\eta$ that cover the set.
Talagrand's chaining functionals $\gamma_2$ and $\gamma_1$ of a set with a semi-metric~\cite{dirksen2015tail} measure its size at all scales. They are bounded by
Dudley-type entropy integrals: for every set $\mathcal A$ with a semi-metric $\rho$,
\begin{equation}\label{eq:dudley}
\gamma_2(\mathcal A,\rho)\le C\int_0^\infty\sqrt{\log\mathcal{N}(\mathcal A,\rho,\eta)}\,d\eta,\qquad\gamma_1(\mathcal A,\rho)\le C\int_0^\infty\log\mathcal{N}(\mathcal A,\rho,\eta)\,d\eta .
\end{equation}

\begin{theorem}[Mixed-tail chaining~{\cite[Theorem~3.5]{dirksen2015tail}}]
\label{thm:dirksen}
Let $(X_a)_{a\in\mathcal A}$ be a process and $\rho_1,\rho_2$ semi-metrics on $\mathcal A$ with
$\Pr\bigl(|X_a-X_{a'}|>\sqrt\xi\,\rho_2(a,a')+\xi\,\rho_1(a,a')\bigr)\le2e^{-\xi}$ for all $a,a'\in\mathcal A$ and $\xi\ge0$. Then for every $a_0\in\mathcal A$ and
$\xi\ge1$, with probability at least $1-e^{-\xi}$,
\[
\sup_{a\in\mathcal A}|X_a-X_{a_0}|\le C\bigl(\gamma_2(\mathcal A,\rho_2)+\gamma_1(\mathcal A,\rho_1)\bigr)+C\bigl(\sqrt\xi\,\operatorname{diam}_{\rho_2}(\mathcal A)+\xi\operatorname{diam}_{\rho_1}(\mathcal A)\bigr).
\]
\end{theorem}

With Bernstein's inequality~\eqref{eq:bernstein}, increments with variance $v$ and range $b$ give the semi-metrics $\rho_2=C\sqrt{v/t}$ and $\rho_1=Cb/t$, so the variance
enters the $\varepsilon^{-2}$ variance term of the final bound and the range only the $\varepsilon^{-1}$ term. In Section~\ref{subsec:proof_overview} the semi-metrics are
written out where the theorem is applied.

\subsection{Table of symbols}
Table~\ref{tab:symbols} collects the symbols used across sections; every other quantity is written out where it is used. Throughout, all norms on $\R^N$ and $\R^{2t}$ are
Euclidean, and $\mathcal{H}$ carries its RKHS norm.

\begin{table}[H]
\centering\small
\begin{tabular}{@{}lp{0.55\linewidth}l@{}}
\toprule
Symbol & Meaning & Defined in\\
\midrule
$X$, $N$ & compact subset of $\R^N$ & Theorem~\ref{thm:intro_uniform}\\
$d$, $V$, $C_0$ & chord entropy of $X$ & \eqref{eq:hyp}\\
$\mathcal{M}$ & compact $d$-dimensional submanifold of $\R^N$ of positive reach & Section~\ref{subsec:intro_main_result}\\
$\mu$, $\sigma$ & mixing measure on scales; bandwidth & \eqref{eq:gaussian-kernel}\\
$t$, $\varepsilon$, $\delta$ & number of frequencies; relative error; failure probability & Theorem~\ref{thm:intro_uniform}\\
$T$ & cap on the scales & \eqref{eq:cap}\\
$\AX$, $\LX$ & $d+\log\frac V\delta$; $\log\bigl(1+\log\frac{e\,m_2(T)T}\varepsilon\bigr)$ & Section~\ref{subsec:intro_main_result}\\
$s_i$, $g_i$ & scale $s_i\sim\mu$ and Gaussian $g_i\sim\mathcal{N}(0,I_N)$; the $i$th frequency is $\sqrt{s_i}\,g_i/\sigma$ & \eqref{eq:rff-map}\\
$\stl_i$ & truncated scale $s_i\mathbf 1\{s_i\le T\}$ & Section~\ref{sec:body-prelims}\\
$m_2(T)$, $m_4(T)$ & $\mathbb{E}[s^2\mathbf 1\{s\le T\}]$, $\mathbb{E}[s^4\mathbf 1\{s\le T\}]$ & Section~\ref{subsec:intro_main_result}\\
$\VM$ & normalized volume of $\mathcal{M}$ & Section~\ref{subsec:intro_main_result}\\
$K_\sigma$, $D_K$ & scale-mixture kernel; kernel distance & \eqref{eq:gaussian-kernel}, Section~\ref{sec:body-prelims}\\
$\phi$ & RFF map $\R^N\to\R^{2t}$ & \eqref{eq:rff-map}\\
$\Delta$, $\lambda$, $u$ & chord $y-x$ of $X$; its length $\|\Delta\|$; its direction $\Delta/\lambda$ & Section~\ref{subsec:reduction}\\
$\Dir=\Dir_X$ & closure of the set of chord directions & Section~\ref{subsec:intro_main_result}\\
$Z$, $\widetilde Z$ & relative error $\|\phi(x)-\phi(y)\|^2/D_K(x,y)^2-1$; its truncated centered version & Section~\ref{subsec:reduction}\\
$Y(\lambda u)$ & $\frac1t\sum_i\bigl[(1-\cos(\lambda\sqrt{\stl_i}\langle g_i,u\rangle))-\mathbb{E}(1-\cos(\lambda\sqrt{\stl_i}\langle g_i,u\rangle))\bigr]/\lambda^2$ & \eqref{eq:Ydef}\\
$Y_0(u)$ & $\frac1{2t}\sum_i\bigl[\stl_i\langle g_i,u\rangle^2-\mathbb{E}\stl_i\bigr]$, the value of $Y$ at length $0$ & \eqref{eq:Y0def}\\
$\lambda_0$ & cutoff for very short chords & Section~\ref{app:nfree-short}\\
$\mathcal{N}$, $\gamma_1$, $\gamma_2$ & covering numbers; Talagrand's chaining functionals & Sections~\ref{subsec:intro_main_result}, \ref{subsec:chaining}\\
$\rch$, $\vol$ & reach; $d$-dimensional volume & Section~\ref{sec:body-prelims}\\
$P$, $\mu_P$, $w$, $\widehat w$ & finite sample of $X$; kernel centroid; kernel weight and its RFF estimate & Definition~\ref{def:kernel-weights-avg}\\
$\psi$, $\mathcal{H}$ & canonical feature map and RKHS of $K_\sigma$ & Section~\ref{sec:body-prelims}\\
$\check C_\alpha$, $VR_\alpha$ & weighted \v{C}ech and Rips filtrations & Section~\ref{subsec:gkpd}\\
\bottomrule
\end{tabular}
\caption{Symbols used across sections.}
\label{tab:symbols}
\end{table}

%% file: sections/s4_proof.tex
\section{Proof of Theorem~\ref{thm:intro_uniform}}
\label{subsec:proof_overview}
We prove Theorem~\ref{thm:intro_uniform} and Corollary~\ref{cor:manifolds}. We reduce the theorem to a supremum over chords, truncate the scales and
divide out the kernel distance (Section~\ref{subsec:reduction}). The covering hypothesis~\eqref{eq:hyp} gives the chaining functionals
(Section~\ref{app:nfree-setup}). We then treat very short chords, of length at most a cutoff $\lambda_0$ (Section~\ref{app:nfree-short}), medium chords
(Section~\ref{subsec:main-medium}) and long chords, of length at least $2$ (Section~\ref{app:nfree-long}). Section~\ref{app:nfree-glue} bounds the truncation and solves
for $t$, and Section~\ref{subsec:manifold-proof} shows that manifolds satisfy~\eqref{eq:hyp}.

\subsection{Reduction, truncation and the numerator}
\label{subsec:reduction}
We first reduce to $\sigma=1$. The kernel and the RFF map are unchanged under $x\mapsto x/\sigma$ together with $\sigma\mapsto1$, and the
hypothesis~\eqref{eq:hyp} is stated for $X/\sigma$. So we may assume $\sigma=1$. Throughout, $X\subset\R^N$ is compact with chord entropy $(d,V,C_0)$ at scale $1$,
$\Dir=\Dir_X$, and $C$ denotes a constant depending only on $C_0$, whose value may change from line to line.

Next we write the relative error as an average over features. Every comparison between $x,y\in X$ depends only on the chord
$\Delta=y-x$, of length $\lambda=\|\Delta\|$ and direction $u=\Delta/\lambda\in\Dir$. As $\sigma=1$, $\|\phi(x)-\phi(y)\|^2=\frac2t\sum_{i}\bigl(1-\cos(\sqrt{s_i}\gu\Delta)\bigr)$
and $D_K(x,y)^2=2\,\hk{\lambda}$. So it suffices to bound, uniformly over $\Delta\in(X-X)\setminus\{0\}$,
\[
Z(\Delta):=\frac{\|\phi(x)-\phi(y)\|^2}{D_K(x,y)^2}-1=\frac1t\sum_{i=1}^t\frac{1-\cos\bigl(\sqrt{s_i}\,\gu{\Delta}\bigr)}{\hk{\|\Delta\|}}-1 ,
\]
where each summand of the sum has mean $1$.

Let $T\ge1$ be the cap. We replace each $s_i$ by $\stl_i=s_i\mathbf 1\{s_i\le T\}$ in the numerators only, and center. This gives the truncated process
\[
\widetilde Z(\Delta):=\frac1t\sum_{i=1}^t\frac{\bigl(1-\cos(\sqrt{\stl_i}\,\gu{\Delta})\bigr)-\mathbb{E}\bigl(1-\cos(\sqrt{\stl_i}\,\gu{\Delta})\bigr)}{\hk{\|\Delta\|}} .
\]
Here $\mathbb{E}$ is over $s_i\sim\mu$ and $g_i\sim\mathcal N(0,I_N)$. Every $\stl_i$ is at most $T$, and $\mathbb{E}\stl_i^2=m_2(T)$, $\mathbb{E}\stl_i^4=m_4(T)$.

We now split $Z$ into the truncated process, a deterministic bias and the features above the cap. A feature with $s_i>T$ has $\stl_i=0$, so it
contributes $0$ to the uncentered part of $\widetilde Z$, while its centering term stays; a feature with $s_i\le T$ has $\stl_i=s_i$. Collect the features with $s_i>T$ in
$Z_>(\Delta):=\frac1t\sum_{i:\,s_i>T}\bigl(1-\cos(\sqrt{s_i}\,\gu{\Delta})\bigr)/\hk{\|\Delta\|}\ge0$. Then all random terms cancel in the middle term:
\begin{equation}\label{eq:split}
Z(\Delta)=\widetilde Z(\Delta)+\underbrace{\Bigl(\frac{\mathbb{E}\bigl[1-\cos(\sqrt{\stl_1}\,\langle g_1,\Delta\rangle)\bigr]}{\hk{\|\Delta\|}}-1\Bigr)}_{\text{deterministic bias }b(\Delta)}+Z_>(\Delta).
\end{equation}

Section~\ref{app:nfree-glue} shows that the bias $b(\Delta)$ is at most $\varepsilon/12$ in absolute value (Lemma~\ref{lem:bias}). It
also shows that $\sup_\Delta Z_>(\Delta)\le\varepsilon/6$ except with probability $\delta/8$ (Lemma~\ref{lem:above-cap}). So it suffices to show
\[
|\widetilde Z(\Delta)|\le\varepsilon/2\qquad\text{for every chord }\Delta\ne0.
\]

For chords of length $\lambda\le2$ we move the kernel distance out of the chaining. For $0<\lambda\le2$ and $u\in\Dir$ we chain the process
\begin{equation}\label{eq:Ydef}
Y(\lambda u):=\frac1t\sum_{i=1}^t\frac{\bigl(1-\cos(\lambda\sqrt{\stl_i}\,\gu u)\bigr)-\mathbb{E}\bigl(1-\cos(\lambda\sqrt{\stl_i}\,\gu u)\bigr)}{\lambda^2}
=\widetilde Z(\lambda u)\,\frac{\hk{\lambda}}{\lambda^2},
\end{equation}
whose denominator $\lambda^2$ is deterministic and does not depend on $\mu$.

Next we see that a bound on $Y$ gives one on $\widetilde Z$. By Lemma~\ref{lem:gsm-h}(i)--(ii), $\hk\lambda/\lambda^2$ is at least $\gk$ for
$\lambda\le1$ and at least $\gk/4$ for $\lambda\le2$. So for chords of length at most $2$ it suffices to bound $|Y|$ by a multiple of $\gk\varepsilon$:
\begin{equation}\label{eq:numerator}
|\widetilde Z(\lambda u)|\le\frac{4\,|Y(\lambda u)|}{1-e^{-1/2}}\quad(0<\lambda\le2),\qquad |\widetilde Z(\lambda u)|\le\frac{|Y(\lambda u)|}{1-e^{-1/2}}\quad(0<\lambda\le1).
\end{equation}

We treat the chords in three ranges of length. For fixed $s_1,\dots,s_t$ and $g_1,\dots,g_t$, $\widetilde Z$ and $Y$ are continuous away
from $0$, so all suprema below may be taken over countable dense subsets and are measurable. The ranges, with $\lambda_0<1$ chosen in Section~\ref{app:nfree-short}, are
\[
\lambda\le\lambda_0,\qquad\lambda_0\le\lambda\le2,\qquad\lambda\ge2 .
\]

Write $t_C(\varepsilon)$ for the right-hand side of~\eqref{eq:intro_sample_complexity} with constant $C$. The bounds on $\widetilde Z$ below use $T$ only through $\stl_i\le T$ and $\mathbb{E}_{s\sim\mu}[\stl_1]\ge\frac{23}{24}$. They take the form
\begin{equation}\label{eq:Ztilde-goal}
t\ge t_C(\varepsilon)\quad\Longrightarrow\quad\Pr\Bigl(\sup_{\Delta\ne0}|\widetilde Z(\Delta)|\le\frac\varepsilon2\Bigr)\ge1-\frac{3\delta}4 .
\end{equation}

\begin{lemma}[Reduction to $\varepsilon\le1/2$]
\label{lem:eps-half}
Fix $\delta\in(0,1)$ and $T\ge1$ with $\mathbb{E}_{s\sim\mu}[\stl_1]\ge\frac{23}{24}$. Suppose that~\eqref{eq:Ztilde-goal} holds with constant $C$ for every $\varepsilon\in(0,\frac12]$. Then~\eqref{eq:Ztilde-goal} holds with constant $8C$ for every $\varepsilon\in(\frac12,1)$.
\end{lemma}

\begin{proof}
Let $\varepsilon\in(\frac12,1)$ and $t\ge t_{8C}(\varepsilon)$. We first show $t\ge t_C(\frac12)$. For the $\log\log$ term, $e\,m_2(T)T\ge e(\frac{23}{24})^2>1$ by~\eqref{eq:trunc-order}, so both logarithms
below are positive and, as $\varepsilon<1$,
\[
L_{1/2,\mu,T}=\log\bigl(1+\log(2e\,m_2(T)T)\bigr)\le\LX+\log2 .
\]
As $\AX\ge1$, this gives $\AX+L_{1/2,\mu,T}\le2(\AX+\LX)$. With $\varepsilon^{-1}\ge1$, each term of $t_C(\frac12)$ is at most $8$ times the same term of $t_C(\varepsilon)$, so
\[
t_C(\tfrac12)\le t_{8C}(\varepsilon)\le t .
\]
Hence~\eqref{eq:Ztilde-goal} at accuracy $\frac12$ applies. With probability at least $1-\frac{3\delta}4$ it gives
\[
\sup_{\Delta\ne0}|\widetilde Z(\Delta)|\le\frac14<\frac\varepsilon2 .\qedhere
\]
\end{proof}
So in the rest of the proof $\varepsilon\in(0,\frac12]$.

\subsection{Chaining functionals from the covering}
\label{app:nfree-setup}
We turn the covering hypothesis~\eqref{eq:hyp} into the two inputs of chaining. These are the chaining functionals $\gamma_1,\gamma_2$
of the directions and of the long chords, and the moments of the largest Gaussian width $\sup_{u\in\Dir}\langle g,u\rangle$. Recall that $\mathcal{N}(S,\rho,\eta)$ is the
least number of $\rho$-balls of radius $\eta$ covering $S$ (Section~\ref{subsec:chaining}). It does not involve the kernel.

\begin{corollary}[Chaining functionals]
\label{cor:gamma}
Let $X$ have chord entropy $(d,V,C_0)$ at scale $1$. Then
\begin{equation}
\label{eq:nfree-gamma}
\begin{gathered}
\gamma_2(\Dir,\|\cdot\|)^2\le C(\HMx),\qquad\gamma_1(\Dir,\|\cdot\|)\le C(\HMx),\\
\gamma_2\bigl(\{\Delta\in X-X:\|\Delta\|\ge2\},\ \min\{1,\|\Delta-\Delta'\|\}\bigr)^2\le C(\HMx),\\
\gamma_1\bigl(\{\Delta\in X-X:\|\Delta\|\ge2\},\ \min\{1,\|\Delta-\Delta'\|\}\bigr)\le C(\HMx).
\end{gathered}
\end{equation}
Moreover, there is a constant $C_1\ge1$ depending only on $C_0$ such that, for $g\sim\mathcal{N}(0,I_N)$,
\begin{equation}
\label{eq:width-moments}
\mathbb{E}\sup_{u\in\Dir}\langle g,u\rangle^2\le C_1(\HMx),\qquad\mathbb{E}\sup_{u\in\Dir}\langle g,u\rangle^4\le C_1(\HMx)^2 .
\end{equation}
\end{corollary}

\begin{proof}
For~\eqref{eq:nfree-gamma} we use Dudley's bound~\eqref{eq:dudley}. The set $\Dir$ has diameter $2$, and one ball of radius $1$ in the distance
$\min\{1,\|\Delta-\Delta'\|\}$ covers the long chords at scales $\eta\ge1$. So for $\eta\ge1$ the covering numbers are at most those at $\eta=1$, and they are $1$ beyond the diameter. As $d\ge1$ and
$\int_0^2\log\frac e\eta\,d\eta<\infty$, \eqref{eq:hyp} bounds the $\gamma_1$ integrals, and by the Cauchy--Schwarz inequality the squares of the $\gamma_2$ integrals, by
\[
C\int_0^2\Bigl(\log V+d\log\frac e{\min\{\eta,1\}}\Bigr)\,d\eta\le C(\HMx).
\]
For~\eqref{eq:width-moments}, Dudley's bound gives $\mathbb{E}\sup_{u\in\Dir}\langle g,u\rangle\le C\gamma_2(\Dir,\|\cdot\|)\le C\sqrt{\HMx}$. The supremum is nonnegative, as
$\Dir=-\Dir$, and is a $1$-Lipschitz function of $g$, as $\Dir$ lies in the unit sphere. So by Gaussian concentration it exceeds its mean by $r$ with probability at most
$e^{-r^2/2}$. Integrating this tail and using $\HMx\ge1$ gives
\[
\mathbb{E}\sup_{u\in\Dir}\langle g,u\rangle^k\le C\bigl(\sqrt{\HMx}\bigr)^k\qquad(k=2,4).\qedhere
\]
\end{proof}
We fix $C_\star:=192(1+C_1)$ in the cap condition~\eqref{eq:cap}; it depends only on $C_0$.

\subsection{Very short chords}
\label{app:nfree-short}
We bound $|\widetilde Z|$ on chords of length at most $\lambda_0$. Here we do not chain over the length. A Taylor expansion reduces
$Y(\lambda u)$ to its value at length $0$, a quadratic process in the direction $u$ alone, which we chain over $\Dir$ with Theorem~\ref{thm:dirksen}. The Taylor
remainder is controlled by Markov's inequality, uniformly in $u$. The quadratic process is
\begin{equation}\label{eq:Y0def}
Y_0(u):=\frac1{2t}\sum_{i=1}^t\bigl[\stl_i\gu u^2-\mathbb{E}\stl_i\bigr],\qquad u\in\Dir .
\end{equation}

Next we bound the average that controls the Taylor remainder. By independence of $\stl_i$ and $g_i$ and by~\eqref{eq:width-moments}, its mean
is at most $C_1m_2(T)(\HMx)^2$. So by Markov's inequality, with probability at least $1-\delta/8$,
\begin{equation}
\label{eq:nfree-fourth}
\frac1t\sum_{i=1}^t\stl_i^2\sup_{u\in\Dir}\gu u^4\le\frac{8C_1m_2(T)(\HMx)^2}{\delta}.
\end{equation}

We choose the cutoff so that the Taylor remainder stays within the error budget for every $\lambda\le\lambda_0$. It is deterministic and does not
depend on $t$:
\[
\lambda_0:=\biggl(\frac{\gk\,\varepsilon\,\delta}{m_2(T)\bigl(8C_1(\HMx)^2+3\bigr)}\biggr)^{1/2}<1 .
\]

\begin{lemma}[The quadratic process]
\label{lem:weighted-quadratic}
With probability at least $1-\delta/8$,
\[
\sup_{u\in\Dir}|Y_0(u)|\le C\Bigl(\sqrt{\frac{m_2(T)\bigl(\HMx+\log\frac{24}\delta\bigr)}{t}}+\frac{T\bigl(\HMx+\log\frac{24}\delta\bigr)}{t}\Bigr).
\]
\end{lemma}

\begin{proof}
We first write an increment of $Y_0$ as an average of products of independent Gaussians. For $u,u'\in\Dir$,
$2\bigl(Y_0(u)-Y_0(u')\bigr)=\frac1t\sum_i\stl_i\,\gu{u-u'}\,\gu{u+u'}$. As $\|u\|=\|u'\|=1$, the Gaussians $\gu{u-u'}$ and $\gu{u+u'}$ are uncorrelated, hence
independent; they are centered, with standard deviations $\|u-u'\|$ and $\|u+u'\|\le2$. So each summand is centered given $\stl_i$, and is
\[
\stl_i\,\gu{u-u'}\,\gu{u+u'}\qquad\text{with }\stl_i\le T .
\]

Next we check Bernstein's moment condition for the increments. Since $\stl_i\le T$ and $(p-1)!!^2\le p!$\,\footnote{For an integer $n\ge1$, $n!!$ is the product of
the integers from $n$ down to $1$ or $2$ with the same parity as $n$, e.g.\ $5!!=5\cdot3\cdot1$; for a standard Gaussian $\gamma$,
$\mathbb{E}|\gamma|^p=(p-1)!!$ for even $p$, and $\mathbb{E}|\gamma|^p\le(p-1)!!$ for odd $p$.}, for $p\ge2$,
\[
\mathbb{E}\bigl|\stl_i\gu{u-u'}\gu{u+u'}\bigr|^p\le T^{p-2}m_2(T)\,p!\,(2\|u-u'\|)^p .
\]
So the increments have variance $Cm_2(T)\|u-u'\|^2$ and range $CT\|u-u'\|$.

At a fixed $u$, the summands $\stl_i\gu u^2-\mathbb{E}\stl_i$ also satisfy Bernstein's condition, with variance $Cm_2(T)$ and range $CT$. Indeed
$\mathbb{E}\stl_i^p\le T^{p-2}m_2(T)$ and $(\mathbb{E}\stl_i)^p\le m_2(T)^{p/2}\le T^{p-2}m_2(T)$, so
\[
\mathbb{E}\bigl|\stl_i\gu u^2-\mathbb{E}\stl_i\bigr|^p\le2^p\bigl(\mathbb{E}\stl_i^p\,\mathbb{E}\gu u^{2p}+(\mathbb{E}\stl_i)^p\bigr)\le C^pT^{p-2}m_2(T)\,p!.
\]

Finally we chain. Apply Theorem~\ref{thm:dirksen} with the distances $C\sqrt{m_2(T)/t}\,\|u-u'\|$ and $C(T/t)\|u-u'\|$, the bound~\eqref{eq:bernstein} at a fixed $u$,
and~\eqref{eq:nfree-gamma}, at the tail level $\log(24/\delta)$. This gives the claim with failure probability at most
\[
3\cdot\frac{\delta}{24}=\frac\delta8 .\qedhere
\]
\end{proof}

\begin{lemma}[Taylor remainder]
\label{lem:incr-short}
For $u\in\Dir$ and $0<\lambda\le1$,
\[
|Y(\lambda u)-Y_0(u)|\le\frac{\lambda^2}{24}\Bigl(\frac1t\sum_{i=1}^t\stl_i^2\gu u^4+3m_2(T)\Bigr).
\]
\end{lemma}

\begin{proof}
By the Taylor bounds $\frac{w^2}2-\frac{w^4}{24}\le1-\cos w\le\frac{w^2}2$ with $w=\lambda\zi$,
\[
-\frac{\lambda^2\stl_i^2\gu u^4}{24}\le\frac{1-\cos(\lambda\sqrt{\stl_i}\gu u)}{\lambda^2}-\frac{\stl_i\gu u^2}2\le0 .
\]
Average over $i$. The means differ in the same way, with $\mathbb{E}\stl_i^2\gu u^4=3\,\mathbb{E}\stl_i^2=3m_2(T)$.
\end{proof}

\begin{corollary}[Very short chords]
\label{cor:very-short}
If $t\ge C\bigl(m_2(T)\varepsilon^{-2}+T\varepsilon^{-1}\bigr)\bigl(\HMx+\log\frac{24}\delta\bigr)$, then with probability at least $1-\delta/4$,
$|\widetilde Z(\lambda u)|\le\varepsilon/12$ for all $0<\lambda\le\lambda_0$ and $u\in\Dir$.
\end{corollary}

\begin{proof}
Work on the intersection of the event~\eqref{eq:nfree-fourth} and the event of Lemma~\ref{lem:weighted-quadratic}, of probability at least $1-\delta/4$. Choose the
constant in the condition on $t$ so large that $\sup_u|Y_0(u)|\le\gk\varepsilon/24$. For $\lambda\le\lambda_0$ and $u\in\Dir$, Lemma~\ref{lem:incr-short}
and~\eqref{eq:nfree-fourth} give
\[
\begin{aligned}
|Y(\lambda u)-Y_0(u)|&\le\frac{\lambda_0^2}{24}\Bigl(\frac{8C_1m_2(T)(\HMx)^2}{\delta}+3m_2(T)\Bigr)\\
&\le\frac{\lambda_0^2\,m_2(T)\bigl(8C_1(\HMx)^2+3\bigr)}{24\,\delta}=\frac{\gk\,\varepsilon}{24}.
\end{aligned}
\]
So $|Y(\lambda u)|\le\gk\varepsilon/12$, and~\eqref{eq:numerator} with $\lambda\le1$ gives $|\widetilde Z(\lambda u)|\le\varepsilon/12$.
\end{proof}

\subsection{Medium chords}
\label{subsec:main-medium}
We treat chords of length between $\lambda_0$ and $2$ by chaining. The errors at nearby chords are strongly correlated, since they
use the same features. Chaining exploits this: it pays only for the small differences between nearby chords. A union bound over a net misses this, and it would
need a Lipschitz bound between net points that depends on $N$.

Next we list the three lemmas. Lemmas~\ref{lem:body-incr} and~\ref{lem:incr-length} give Bernstein-type bounds for changes of $Y$ in direction and
in length. Lemma~\ref{lem:body-medium} chains over both. In each lemma the variance involves only $m_2(T)$ or $m_4(T)$, and the range only $T$:
\[
\text{variance}\in\{Cm_2(T)\,\rho^2,\ Cm_4(T)\,\rho^2\},\qquad\text{range}=CT\rho,
\]
where $\rho$ is the size of the change.

\begin{lemma}[Change in direction]
\label{lem:body-incr}
Let $0<\lambda\le2$ and $u,u'\in\Dir$. Then $Y(\lambda u)-Y(\lambda u')$ is the average over $i\le t$ of the independent centered variables
\[
\frac{\cos\bigl(\lambda\sqrt{\stl_i}\,\gu{u'}\bigr)-\cos\bigl(\lambda\sqrt{\stl_i}\,\gu u\bigr)}{\lambda^2},
\]
which satisfy Bernstein's moment condition with variance $Cm_2(T)\|u-u'\|^2$ and range $CT\|u-u'\|$.
\end{lemma}

\begin{proof}
We first write the difference of two cosines as a product of two sines, one of which is small when $u$ is close to $u'$:
\[
\cos\bigl(\lambda\sqrt{\stl_i}\gu{u'}\bigr)-\cos\bigl(\lambda\sqrt{\stl_i}\gu u\bigr)
=2\sin\Bigl(\lambda\sqrt{\stl_i}\,\Bigl\langle g_i,\frac{u+u'}2\Bigr\rangle\Bigr)\sin\Bigl(\lambda\sqrt{\stl_i}\,\frac{\gu{u-u'}}2\Bigr).
\]
Its absolute value is at most $\lambda^2\stl_i\,|\langle g_i,(u+u')/2\rangle|\,|\gu{u-u'}|$.

Next we check that the variables are centered. The Gaussians $\langle g_i,(u+u')/2\rangle$ and $\gu{u-u'}$ have covariance $\frac12(\|u\|^2-\|u'\|^2)=0$. So they are
independent of each other and of $\stl_i$, with standard deviations at most $1$ and $\|u-u'\|$. Conditionally on $\stl_i$, both cosines have the same mean, as
$\|u\|=\|u'\|=1$:
\[
\mathbb{E}\bigl[\cos(\lambda\sqrt{\stl_i}\gu u)\,\big|\,\stl_i\bigr]=e^{-\stl_i\lambda^2/2}=\mathbb{E}\bigl[\cos(\lambda\sqrt{\stl_i}\gu{u'})\,\big|\,\stl_i\bigr].
\]

Finally we bound the moments. For $p\ge2$, since $\stl_i\le T$ and $(p-1)!!^2\le p!$,
\begin{align*}
\mathbb{E}\Bigl|\frac{\cos(\lambda\sqrt{\stl_i}\gu{u'})-\cos(\lambda\sqrt{\stl_i}\gu u)}{\lambda^2}\Bigr|^p
&\le T^{p-2}\,\mathbb{E}\stl_i^2\;\mathbb{E}\Bigl|\Bigl\langle g_i,\frac{u+u'}2\Bigr\rangle\Bigr|^p\,\mathbb{E}|\gu{u-u'}|^p\\
&\le T^{p-2}m_2(T)\,p!\,\|u-u'\|^p .\qedhere
\end{align*}
\end{proof}

The second lemma controls changes of length at a fixed direction. Since the denominator of $Y$ is the deterministic $\lambda^2$, only the
numerator moves. Its change in the squared length is governed by the quartic term $\stl_i^2\gu u^4$, and its change in the log-length by the quadratic term:
\[
\text{squared length}\ \leftrightarrow\ \stl_i^2\gu u^4,\qquad\text{log-length}\ \leftrightarrow\ \stl_i\gu u^2 .
\]

\begin{lemma}[Change in length]
\label{lem:incr-length}
Let $u\in\Dir$ and $0<\lambda,\lambda'\le2$. Then $Y(\lambda u)-Y(\lambda'u)$ is the average over $i\le t$ of independent centered variables that satisfy
Bernstein's moment condition both
\begin{romanenumerate}
\item with variance $Cm_4(T)\,|\lambda^2-\lambda'^2|^2$ and range $CT\min\{1,|\log\lambda-\log\lambda'|\}$, and
\item with variance $Cm_2(T)\min\{1,|\log\lambda-\log\lambda'|\}^2$ and range $CT\min\{1,|\log\lambda-\log\lambda'|\}$.
\end{romanenumerate}
\end{lemma}

\begin{proof}
The $i$th variable is the difference of $\frac{1-\cos(\lambda\sqrt{\stl_i}\gu u)}{\lambda^2}-\frac{1-\cos(\lambda'\sqrt{\stl_i}\gu u)}{\lambda'^2}$ and its mean. We bound this
difference in log-length and in squared length, and then the moments.

The derivative of the first fraction in $\log\lambda$ is
\[
\stl_i\gu u^2\Bigl(\frac{\sin(\lambda\zi)}{\lambda\zi}-\frac{2\bigl(1-\cos(\lambda\zi)\bigr)}{(\lambda\zi)^2}\Bigr).
\]
Both quotients in the parentheses lie in $[-1,1]$, so the derivative is at most $2\stl_i\gu u^2$ in absolute value. As both fractions lie in $[0,\stl_i\gu u^2/2]$, the
difference is at most
\[
2\stl_i\gu u^2\min\{1,|\log\lambda-\log\lambda'|\}.
\]

The derivative of the first fraction in $\lambda^2$ is
\[
\frac{\lambda\zi\,\sin(\lambda\zi)-2\bigl(1-\cos(\lambda\zi)\bigr)}{2\lambda^4}.
\]
For every real $w$, $w\sin w-2(1-\cos w)=-w^3\int_0^1(1-\theta)\theta\sin(\theta w)\,d\theta$, and $|\sin(\theta w)|\le\theta|w|$. So the numerator is at most
$(\lambda\zi)^4/12$ in absolute value, and the difference is at most
\[
\stl_i^2\gu u^4\,|\lambda^2-\lambda'^2|/24 .
\]

For $p\ge2$, the $i$th centered variable has $p$th absolute moment at most $2^p$ times that of the difference. For (i), use the squared-length bound
twice and the log-length bound $p-2$ times. With $\stl_i\le T$, $\mathbb{E}\stl_i^{p+2}\le T^{p-2}m_4(T)$, $\mathbb{E}\gu u^{2p+4}\le2^{p+2}(p+2)!$ and $(p+2)!\le4^pp!$,
\begin{multline*}
2^p\,\mathbb{E}\Bigl[\Bigl(\frac{\stl_i^2\gu u^4|\lambda^2-\lambda'^2|}{24}\Bigr)^2\bigl(2\stl_i\gu u^2\min\{1,|\log\lambda-\log\lambda'|\}\bigr)^{p-2}\Bigr]\\
\le C^p|\lambda^2-\lambda'^2|^2\bigl(T\min\{1,|\log\lambda-\log\lambda'|\}\bigr)^{p-2}m_4(T)\,p!.
\end{multline*}
For (ii), use the log-length bound alone, with $\mathbb{E}\stl_i^p\le T^{p-2}m_2(T)$:
\begin{multline*}
2^p\,\mathbb{E}\bigl(2\stl_i\gu u^2\min\{1,|\log\lambda-\log\lambda'|\}\bigr)^p\\
\le C^p\min\{1,|\log\lambda-\log\lambda'|\}^2\bigl(T\min\{1,|\log\lambda-\log\lambda'|\}\bigr)^{p-2}m_2(T)\,p!.\qedhere
\end{multline*}
\end{proof}

\begin{lemma}[Medium chords: chaining over length and direction together]
\label{lem:body-medium}
Let $T$ be a cap, $0<\lambda_0<1$ deterministic and $0<\varepsilon\le\frac12$. If
\[
t\ge CT\varepsilon^{-1}\Bigl(\HMx+\Lmid+\log\frac{16}\delta\Bigr)
\]
and either $t\ge Cm_4(T)\varepsilon^{-2}\bigl(\HMx+\log\frac{16}\delta\bigr)$ or $t\ge Cm_2(T)\varepsilon^{-2}\bigl(\HMx+\Lmid+\log\frac{16}\delta\bigr)$, then with
probability at least $1-\delta/4$, $|\widetilde Z(\lambda u)|\le\varepsilon/2$ for all $\lambda\in[\lambda_0,2]$ and $u\in\Dir$.
\end{lemma}

\begin{proof}
We index the medium chords by pairs $(\lambda,u)\in[\lambda_0,2]\times\Dir$ and go from $(\lambda,u)$ to $(\lambda',u')$ through $(\lambda',u)$. There
are two routes, which measure the change of length differently. The first uses the squared length and $m_4(T)$ (Lemma~\ref{lem:incr-length}(i)); the second uses the
log-length and $m_2(T)$ (Lemma~\ref{lem:incr-length}(ii)), and pays $\Lmid$ in the variance term:
\[
\text{first route: }\ m_4(T)\bigl(\HMx\bigr),\qquad\text{second route: }\ m_2(T)\bigl(\HMx+\Lmid\bigr).
\]

The first route starts from the increments. By Lemmas~\ref{lem:incr-length}(i) and~\ref{lem:body-incr}, with $m_2(T)\le Cm_4(T)$ by~\eqref{eq:trunc-order}, Bernstein's
inequality~\eqref{eq:bernstein} applies to the two steps. A union bound over them doubles the failure probability, which only enlarges $C$ (the hypothesis is trivial
when the failure probability exceeds $1$). So the increments of $Y$ satisfy the hypothesis of Theorem~\ref{thm:dirksen} with the semi-metrics
\[
\rho_2=C\sqrt{m_4(T)/t}\,\bigl(|\lambda^2-\lambda'^2|+\|u-u'\|\bigr),\qquad\rho_1=C(T/t)\bigl(\min\{1,|\log\lambda-\log\lambda'|\}+\|u-u'\|\bigr).
\]

Next we bound the chaining functionals of the first route. Without the factors in front, the diameters of $[\lambda_0,2]\times\Dir$ in these two distances are at most $6$ and $3$. The interval
$[\log\lambda_0,\log2]$, of length $\log\frac2{\lambda_0}$, is covered by $1+\frac2\eta\log\frac2{\lambda_0}$ intervals of radius $\eta/2$. With~\eqref{eq:hyp}
and~\eqref{eq:dudley}, and as the squared lengths lie in $(0,4]$,
\[
\gamma_1\bigl([\lambda_0,2]\times\Dir,\ \rho_1\bigr)\le C\frac Tt\bigl(\HMx+\Lmid\bigr),\]\[\gamma_2\bigl([\lambda_0,2]\times\Dir,\ \rho_2\bigr)^2\le C\frac{m_4(T)}t(\HMx).
\]

The first route concludes with Theorem~\ref{thm:dirksen}. At a fixed pair $(\lambda,u)$, the summands of $Y(\lambda u)$ are centered and
$\bigl(1-\cos(\lambda\sqrt{\stl_i}\gu u)\bigr)/\lambda^2\in[0,\stl_i\gu u^2/2]$. So, as in Lemma~\ref{lem:weighted-quadratic}, they satisfy Bernstein's condition with
variance $Cm_2(T)$ and range $CT$. By~\eqref{eq:bernstein} and Theorem~\ref{thm:dirksen} at the tail level $\log(16/\delta)$, with probability at least
$1-3\delta/16\ge1-\delta/4$,
\begin{multline*}
\sup_{\lambda\in[\lambda_0,2],\,u\in\Dir}|Y(\lambda u)|\le C\Biggl(\sqrt{\frac{m_4(T)\bigl(\HMx+\log\frac{16}\delta\bigr)}{t}}\\+\frac{T\bigl(\HMx+\Lmid+\log\frac{16}\delta\bigr)}{t}\Biggr).
\end{multline*}

In the second route, Lemma~\ref{lem:incr-length}(ii) and Lemma~\ref{lem:body-incr} give the same conclusion with
$(|\lambda^2-\lambda'^2|+\|u-u'\|)\sqrt{m_4(T)}$ replaced by $(\min\{1,|\log\lambda-\log\lambda'|\}+\|u-u'\|)\sqrt{m_2(T)}$. With the covering above, \eqref{eq:hyp}
and~\eqref{eq:dudley}, and $\int_0^1\sqrt{\log\bigl(1+\eta^{-1}\log\frac2{\lambda_0}\bigr)}\,d\eta\le C\sqrt{\Lmid}+C$, the $\gamma_2$ term becomes
$C\frac{m_2(T)}t(\HMx+\Lmid)$. Hence, with the same probability,
\begin{multline*}
\sup_{\lambda\in[\lambda_0,2],\,u\in\Dir}|Y(\lambda u)|\le C\Biggl(\sqrt{\frac{m_2(T)\bigl(\HMx+\Lmid+\log\frac{16}\delta\bigr)}{t}}\\+\frac{T\bigl(\HMx+\Lmid+\log\frac{16}\delta\bigr)}{t}\Biggr).
\end{multline*}

In either route, the bound is at most $\gk\varepsilon/8$ under the conditions on $t$. Then~\eqref{eq:numerator} with $\lambda\le2$ gives
\[
|\widetilde Z(\lambda u)|\le\frac{4}{\gk}\cdot\frac{\gk\varepsilon}8=\frac\varepsilon2 .\qedhere
\]
\end{proof}

The lemma replaces a geometric grid of lengths and a union bound over them. The whole range of lengths costs only $\Lmid$: in the first route only in the
range term, in the second also in the variance term.

\subsection{Long chords}
\label{app:nfree-long}
We bound $|\widetilde Z|$ on chords of length at least $2$ by chaining the absolute kernel error. Its denominator is bounded below:
$\hk{\|\Delta\|}\ge1-e^{-1/2}$ for $\|\Delta\|\ge1$ (Lemma~\ref{lem:gsm-h}(iii)). So we chain the numerator over the long chords, with the covering~\eqref{eq:nfree-gamma},
and divide by this constant at the end:
\[
|\widetilde Z(\Delta)|\le\frac{\bigl|\widetilde Z(\Delta)\,\hk{\|\Delta\|}\bigr|}{1-e^{-1/2}}\qquad(\|\Delta\|\ge2).
\]

\begin{lemma}[Long chords]
\label{lem:incr-long}
For every chord $\Delta$,
\[
\widetilde Z(\Delta)\,\hk{\|\Delta\|}=\frac1t\sum_{i=1}^t\Bigl(\mathbb{E}\cos\bigl(\sqrt{\stl_i}\gu\Delta\bigr)-\cos\bigl(\sqrt{\stl_i}\gu\Delta\bigr)\Bigr).
\]
For chords $\Delta,\Delta'$ with $\|\Delta\|,\|\Delta'\|\ge2$, the difference of this quantity at $\Delta$ and at $\Delta'$ is an average of independent centered variables
satisfying Bernstein's condition with variance $C\,\Es\min\{1,\|\Delta-\Delta'\|\}^2$ and range $C\sqrt T\min\{1,\|\Delta-\Delta'\|\}$.
\end{lemma}

\begin{proof}
The identity is the definition of $\widetilde Z$. The $i$th variable is
\[
\Bigl(\mathbb{E}\cos\bigl(\sqrt{\stl_i}\gu\Delta\bigr)-\mathbb{E}\cos\bigl(\sqrt{\stl_i}\gu{\Delta'}\bigr)\Bigr)-\Bigl(\cos\bigl(\sqrt{\stl_i}\gu\Delta\bigr)-\cos\bigl(\sqrt{\stl_i}\gu{\Delta'}\bigr)\Bigr).
\]

We first bound the two differences. The mean $\mathbb{E}\cos(\sqrt{\stl_i}\gu\Delta)=\mathbb{E}_{s\sim\mu}[e^{-s\|\Delta\|^2/2}\mathbf 1\{s\le T\}]+\mu((T,\infty))$ depends only
on $\|\Delta\|$. Its derivative is at most $2/(e\|\Delta\|)\le1$ in absolute value for $\|\Delta\|\ge2$, and $\bigl|\|\Delta\|-\|\Delta'\|\bigr|\le\|\Delta-\Delta'\|$. Also
$\bigl|\cos(\sqrt{\stl_i}\gu\Delta)-\cos(\sqrt{\stl_i}\gu{\Delta'})\bigr|\le\min\{2,\sqrt{\stl_i}\,|\gu{\Delta-\Delta'}|\}$. Here $\gamma_i:=\gu{\Delta-\Delta'}/\|\Delta-\Delta'\|$
is standard Gaussian and independent of $\stl_i$. So the $i$th variable is at most
\[
3\bigl(1+\sqrt{\stl_i}\,|\gamma_i|\bigr)\min\{1,\|\Delta-\Delta'\|\}\quad\text{in absolute value.}
\]

Next we bound the moments. Using $\mathbb{E}\stl_i\le\Es$, $\Es\ge1$, $T\ge1$ and the moments of a standard Gaussian, for $p\ge2$ the $p$th absolute moment is at most
\begin{multline*}
\bigl(3\min\{1,\|\Delta-\Delta'\|\}\bigr)^p\,
\mathbb{E}\Bigl[\bigl(1+\sqrt{\stl_i}\,|\gamma_i|\bigr)^2\bigl(1+\sqrt T\,|\gamma_i|\bigr)^{p-2}\Bigr]\\
\le C^p\,p!\,\Es\min\{1,\|\Delta-\Delta'\|\}^2\bigl(\sqrt T\min\{1,\|\Delta-\Delta'\|\}\bigr)^{p-2}.\qedhere
\end{multline*}
\end{proof}

\begin{corollary}[Long chords]
\label{cor:long}
If $t\ge C\bigl(\Es\,\varepsilon^{-2}+\sqrt T\varepsilon^{-1}\bigr)\bigl(\HMx+\log\frac{24}\delta\bigr)$, then with probability at least $1-\delta/4$, $|\widetilde Z(\Delta)|\le\varepsilon/2$
for every chord $\Delta$ with $\|\Delta\|\ge2$.
\end{corollary}

\begin{proof}
If there is no such chord, there is nothing to prove. Otherwise apply Theorem~\ref{thm:dirksen} to $\widetilde Z(\Delta)\hk{\|\Delta\|}$ on the chords of length at least
$2$. Use the distances $C\sqrt{\Es/t}\,\min\{1,\|\Delta-\Delta'\|\}$ and $C(\sqrt T/t)\min\{1,\|\Delta-\Delta'\|\}$ (Lemma~\ref{lem:incr-long} and~\eqref{eq:bernstein}),
at the tail level $\log(24/\delta)$; at a fixed chord the summands are centered and bounded by $2$. With~\eqref{eq:nfree-gamma}, with probability at least
$1-\delta/8\ge1-\delta/4$,
\begin{align*}
\sup_{\|\Delta\|\ge2}|\widetilde Z(\Delta)|&\le\frac{\sup_{\|\Delta\|\ge2}\bigl|\widetilde Z(\Delta)\hk{\|\Delta\|}\bigr|}{1-e^{-1/2}}\\
&\le C\Biggl(\sqrt{\frac{\Es\bigl(\HMx+\log\frac{24}\delta\bigr)}t}+\frac{\sqrt T\bigl(\HMx+\log\frac{24}\delta\bigr)}t\Biggr)\le\frac\varepsilon2 .\qedhere
\end{align*}
\end{proof}

\subsection{Final result}
\label{app:nfree-glue}
We bound the two parts of~\eqref{eq:split} that come from the truncation, in Lemmas~\ref{lem:bias} and~\ref{lem:above-cap}. It then combines the three
ranges of chord lengths and solves for $t$, which proves Theorem~\ref{thm:intro_uniform}.

\begin{lemma}[The truncation bias]
\label{lem:bias}
For every chord $\Delta\ne0$, the deterministic bias $b(\Delta)$ of~\eqref{eq:split} satisfies $|b(\Delta)|\le\varepsilon/12$.
\end{lemma}

\begin{proof}
We first write the bias as the part of the kernel distance above the cap. For $s\sim\mu$ and $g\sim\mathcal{N}(0,I_N)$ independent,
$\mathbb{E}\cos(\sqrt{\stl}\langle g,\Delta\rangle)=\mathbb{E}[e^{-s\lambda^2/2}\mathbf 1\{s\le T\}]+\mu((T,\infty))$. So
\[
b(\Delta)=\frac{\mathbb{E}\bigl[1-\cos(\sqrt{\stl}\langle g,\Delta\rangle)\bigr]}{\hk{\lambda}}-1=-\frac{\mathbb{E}_{s\sim\mu}\bigl[(1-e^{-s\lambda^2/2})\mathbf 1\{s>T\}\bigr]}{\hk{\lambda}} .
\]
Next we bound it with the cap. Since $1-e^{-s\lambda^2/2}\le s\min\{1,\lambda^2/2\}$ for $s\ge1$, $\hk\lambda\ge\gk\min\{1,\lambda^2\}$ (Lemma~\ref{lem:gsm-h}(i), (iii)) and
$\mathbb{E}_{s\sim\mu}[s\mathbf 1\{s>T\}]\le\gk\varepsilon/12$ (Section~\ref{sec:body-prelims}),
\begin{equation}\label{eq:bias}
|b(\Delta)|\le\frac{\min\{1,\lambda^2/2\}}{\gk\min\{1,\lambda^2\}}\cdot\frac{\gk\,\varepsilon}{12}\le\frac\varepsilon{12}.\qedhere
\end{equation}
\end{proof}

\begin{lemma}[The features above the cap]
\label{lem:above-cap}
With $C_\star=192(1+C_1)$ in~\eqref{eq:cap},
\begin{equation}\label{eq:tail}
\Pr\Bigl(\sup_{\Delta\ne0}Z_>(\Delta)>\frac\varepsilon6\Bigr)\le\frac\delta8 .
\end{equation}
\end{lemma}

\begin{proof}
We first bound one summand of $Z_>$ uniformly over chords. For $\Delta=\lambda u$ with $\lambda\le1$, $1-\cos x\le x^2/2$ and $\hk\lambda\ge\gk\lambda^2$ bound it by
$s_i\gu u^2/(2\gk)$. For $\lambda\ge1$, $1-\cos x\le2$ and $\hk\lambda\ge\gk$ bound it by $2/\gk$. So, uniformly over all chords,
\[
\sup_{\Delta\ne0}Z_>(\Delta)\le B:=\frac2{\gk}\cdot\frac1t\sum_{i=1}^t\mathbf 1\{s_i>T\}\Bigl(1+s_i\sup_{u\in\Dir}\gu u^2\Bigr).
\]
Next we apply Markov's inequality to $B$. By independence of $s_i$ and $g_i$, \eqref{eq:width-moments}, $\mu((T,\infty))\le\mathbb{E}_{s\sim\mu}[s\mathbf 1\{s>T\}]$
(as $T\ge1$) and $\HMx\ge1$, we get $\mathbb{E}B\le\frac2\gk(1+C_1)(\HMx)\,\mathbb{E}_{s\sim\mu}[s\mathbf 1\{s>T\}]$. With the cap condition~\eqref{eq:cap},
\[
\Pr\Bigl(B>\frac\varepsilon6\Bigr)\le\frac{12(1+C_1)(\HMx)}{\gk\,\varepsilon}\,\mathbb{E}_{s\sim\mu}[s\mathbf 1\{s>T\}]\le\frac{12(1+C_1)\delta}{C_\star}=\frac\delta{16}\le\frac\delta8 .\qedhere
\]
\end{proof}
This bound does not involve $t$: the features above the cap are kept, and only their average contribution is controlled.

\begin{proof}[Proof of Theorem~\ref{thm:intro_uniform}]
We first intersect the good events. The very short chords (Corollary~\ref{cor:very-short}), the medium chords (Lemma~\ref{lem:body-medium}) and the long
chords (Corollary~\ref{cor:long}) fail with probability at most $\delta/4$ each. With Lemma~\ref{lem:above-cap}, the total is at most $7\delta/8\le\delta$. On the
intersection, $|\widetilde Z|\le\varepsilon/2$ on every chord, so by~\eqref{eq:split} and Lemma~\ref{lem:bias},
\[
|Z|\le|\widetilde Z|+|b|+Z_>\le\frac\varepsilon2+\frac\varepsilon{12}+\frac\varepsilon6<\varepsilon .
\]

Next we collect the conditions on $t$. By~\eqref{eq:trunc-order}, $\Es\le Cm_2(T)\le Cm_4(T)$, and $\sqrt T\le T$. So the conditions of
Corollaries~\ref{cor:very-short} and~\ref{cor:long} follow from those of Lemma~\ref{lem:body-medium}:
\[
t\ge CT\varepsilon^{-1}\Bigl(\HMx+\Lmid+\log\tfrac{24}\delta\Bigr),\]\[t\ge C\varepsilon^{-2}\min\Bigl\{m_4(T)\bigl(\HMx+\log\tfrac{24}\delta\bigr),\ m_2(T)\bigl(\HMx+\Lmid+\log\tfrac{24}\delta\bigr)\Bigr\}.
\]

Finally we bound $\Lmid$ by the abbreviations of Section~\ref{subsec:intro_main_result}. As $m_2(T)\ge(\frac{23}{24})^2$,
$\log\frac2{\lambda_0}\le C+\log\frac{m_2(T)}{\varepsilon}+2\log(\HMx)+\log\frac1\delta$. The logarithm of $1$ plus a sum of nonnegative terms is at most the sum of the
logarithms of $1$ plus each term, $\log(1+\log x)\le x$ for $x\ge1$, and $m_2(T)\le e\,m_2(T)T$. Hence
\[
\Lmid\le C+\LX+\HMx+\log\frac1\delta\le C+\LX+\AX,\qquad\HMx+\log\frac{24}\delta\le C\AX ,
\]
and the conditions on $t$ become~\eqref{eq:intro_sample_complexity}. For the Gaussian, $T=m_2(T)=m_4(T)=1$, and the second term is at most a constant times the first, so
$t\ge C\varepsilon^{-2}\AX$ suffices.
\end{proof}

\begin{proof}[Proof of Corollary~\ref{thm:additive_uniform}]
Since $\langle\phi(x),\phi(x)\rangle=1=K_\sigma(x,x)$, we have $\|\phi(p)-\phi(q)\|^2-D_K(p,q)^2=2\bigl(K_\sigma(p,q)-\langle\phi(p),\phi(q)\rangle\bigr)$. On the event of
Theorem~\ref{thm:intro_uniform}, the left-hand side is at most $\varepsilon D_K(p,q)^2\le2\varepsilon$ in absolute value, so
\[
|K_\sigma(p,q)-\langle\phi(p),\phi(q)\rangle|\le\varepsilon .\qedhere
\]
\end{proof}

\subsection{Manifolds: proof of Corollary~\ref{cor:manifolds}}
\label{subsec:manifold-proof}
We show that manifolds of positive reach have chord entropy $(d,\VM,C_0)$ with an absolute $C_0$. By scaling, it suffices to take
$\sigma=1$: the set $\mathcal{M}/\sigma$ has reach $\rch(\mathcal{M})/\sigma$ and volume $\vol(\mathcal{M})/\sigma^d$, so $\VM$ is unchanged and $\rss$ becomes $\rsone$.
Lemma~\ref{lem:nfree-cover} treats $\mathcal C^2$ manifolds; Remark~\ref{rem:positive-reach} passes to all manifolds of positive reach. The bounds we prove are
\[
\log\mathcal{N}(\Dir_{\mathcal{M}},\|\cdot\|,\eta),\ \ \log\mathcal{N}\bigl(\{\Delta\in\mathcal{M}-\mathcal{M}:\|\Delta\|\ge2\},\|\cdot\|,\eta\bigr)\ \le\ C\Bigl(\log\VM+d\log\frac e\eta\Bigr).
\]

Next we explain how the covering is built; it does not involve the kernel. Short chords point almost in a tangent direction, and nearby tangent
spaces make a small angle. So short chord directions are covered by nets of the unit spheres of the tangent spaces at the points of a net of $\mathcal{M}$. Long
chords are close to chords between two points of a net of $\mathcal{M}$. The net sizes come from Lemma~\ref{prop:manifold-net}:
\[
\#\bigl(r\text{-net of }\mathcal{M}\bigr)\le\VM\Bigl(\frac{5\rsone}{2r}\Bigr)^d\qquad(r<\rsone/4).
\]

\begin{lemma}[Covering the chord directions and the long chords of a manifold]
\label{lem:nfree-cover}
Let $\mathcal{M}\subset\R^N$ be a compact $d$-dimensional $\mathcal C^2$ manifold without boundary of positive reach, with $\sigma=1$. For $0<\eta\le1$,
\begin{gather*}
\log\mathcal{N}(\Dir_{\mathcal{M}},\|\cdot\|,\eta)\le C\Bigl(\log\VM+d\log\frac{e}{\eta}\Bigr),\\
\log\mathcal{N}\bigl(\mathcal{M}-\mathcal{M},\|\cdot\|,\eta\bigr)\le C\Bigl(\log\VM+d\log\frac{e}{\eta}\Bigr),
\end{gather*}
where $\mathcal{N}(S,\|\cdot\|,\eta)$ is the least number of balls of radius $\eta$ covering $S$, and $C$ is absolute. In particular the long chords
$\{\Delta\in\mathcal{M}-\mathcal{M}:\|\Delta\|\ge2\}$ satisfy the same bound.
\end{lemma}

\begin{proof}
We take nets of $\mathcal{M}$ (adapting~\cite{eftekhari2015new}) at scales proportional to $\eta$ (Figures~\ref{fig:short-chord-proof}
and~\ref{fig:long-chord-proof}). By Lemma~\ref{prop:manifold-net}, $\mathcal{M}$ has an $\eta\rsone/32$-net with at most $\VM(80/\eta)^d$ points, an
$\eta^2\rsone/64$-net with at most $\VM(160/\eta^2)^d$ points, and an $\eta\rsone/8$-net with at most $\VM(20/\eta)^d$ points. It suffices to cover the directions
$(y-x)/\|y-x\|$, $x\ne y$, by balls of radius $\eta/2$, since then their closure is covered at scale $\eta$.

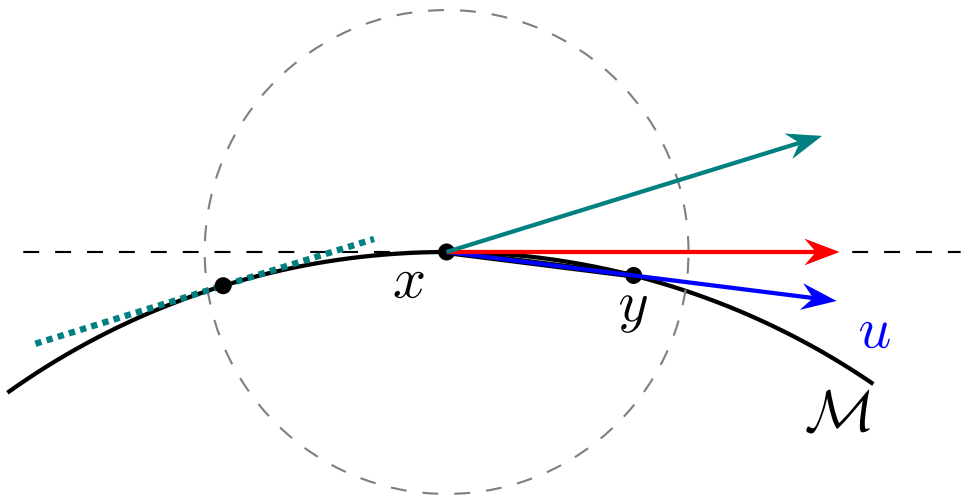
\begin{figure}[ht]
\centering
\begin{tikzpicture}[scale=1.0,>=Stealth]
\draw[thick] plot[domain=-0.62:0.6,samples=80] ({5*sin(\x r)},{5*cos(\x r)-5});
\node at (2.6,-1.05) {$\mathcal{M}$};
\draw[gray,dashed] (0,0) circle (1.6);
\draw[dashed] (-2.8,0) -- (3.4,0);
\draw[teal,densely dotted,very thick] (-2.72,-0.607) -- (-0.48,0.086);
\draw[very thick] (0,0) -- (1.237,-0.155);
\fill (0,0) circle (1.6pt) node[below left] {$x$};
\fill (1.237,-0.155) circle (1.6pt) node[below] {$y$};
\fill (-1.478,-0.223) circle (1.6pt);
\draw[->,blue,thick] (0,0) -- (2.580,-0.324) node[below right] {$u$};
\draw[->,red,thick] (0,0) -- (2.6,0);
\draw[->,teal,thick] (0,0) -- (2.484,0.768);
\end{tikzpicture}
\caption{Short chords in the proof of Lemma~\ref{lem:nfree-cover} (angles exaggerated). The direction $u$ of $y-x$ is close to its normalized projection (red)
onto the tangent space at $x$ (dashed). A net point (unlabelled dot) lies within $\eta\rsone/32$ of $x$ (dashed circle), its tangent space (dotted, teal) makes a small
angle with that at $x$, and the red vector is close to a unit vector of the tangent space at the net point (teal arrow), which a net of that unit sphere covers.}
\label{fig:short-chord-proof}
\end{figure}

First take a short chord, $\|y-x\|\le\eta\rsone/8$, and let $u=(y-x)/\|y-x\|$. By Lemma~\ref{lem:distance_tangent_space}(1), the component of $u$ orthogonal to the
tangent space at $x$ has norm at most $\|y-x\|/(2\rch(\mathcal{M}))\le\eta/16$. So the normalized projection of $u$ onto that tangent space is close to $u$:
\[
\Bigl\|u-\frac{\pi_xu}{\|\pi_xu\|}\Bigr\|\le\bigl(2-2\sqrt{1-(\eta/16)^2}\bigr)^{1/2}\le\frac\eta8 .
\]

Pick a point of the $\eta\rsone/32$-net within $\eta\rsone/32$ of $x$. By~\cite[Theorem~4]{lieutier2024positive}, the largest
principal angle between the tangent spaces at $x$ and at this net point is at most their geodesic distance divided by the reach. By~\cite[Theorem~16]{lieutier2024positive}
(see also~\cite{boissonnat2019reach}), the geodesic distance between points at distance less than $2\rch(\mathcal{M})$ is at most $2\rch(\mathcal{M})$ times the arcsine of
their distance over $2\rch(\mathcal{M})$. So the half-angle has sine at most the distance over $2\rch(\mathcal{M})$, and the sine of the angle is at most
\[
\frac{\eta\rsone/32}{\rch(\mathcal{M})}\le\frac\eta{32}.
\]

Hence the normalized projection of $u$ is within $\eta/32$ of the tangent space at the net point, and within $\eta/16$ of a unit vector of
it. Covering the unit sphere of the tangent space at each net point by $(1+32/\eta)^d$ balls of radius $\eta/16$ covers all short chord directions at scale
$\eta/8+\eta/16+\eta/16\le\eta/2$. The number of balls is at most
\[
\VM(80/\eta)^d(33/\eta)^d .
\]

\begin{figure}[ht]
\centering
\begin{tikzpicture}[scale=1.45,>=Stealth]
\draw[thick] plot[smooth] coordinates {(-0.6,0.35) (0.5,-0.2) (1.8,0.1) (3.2,0.7) (4.3,0.4)};
\node at (4.45,0.15) {$\mathcal{M}$};
\draw[gray,dashed] (0.5,-0.2) circle (0.45); \draw[gray,dashed] (3.2,0.7) circle (0.45);
\draw[->,blue,thick] (0.5,-0.2) -- (3.17,0.69) node[pos=0.4,above,sloped] {\scriptsize$y-x$};
\draw[->,red,thick,dashed] (0.15,-0.06) -- (3.52,0.66);
\fill (0.5,-0.2) circle (1.5pt) node[below left,inner sep=2pt] {$x$};
\fill (3.2,0.7) circle (1.5pt) node[above,inner sep=3pt] {$y$};
\fill[red] (0.15,-0.06) circle (1.3pt);
\fill[red] (3.55,0.67) circle (1.3pt);
\end{tikzpicture}
\caption{Long chords in the proof of Lemma~\ref{lem:nfree-cover}. Moving the endpoints $x,y$ to net points (red) within $\eta^2\rsone/64$ (dashed balls)
changes the chord by at most $\eta^2\rsone/32$, which is small compared with its length, so the direction changes by at most $\eta/2$.}
\label{fig:long-chord-proof}
\end{figure}
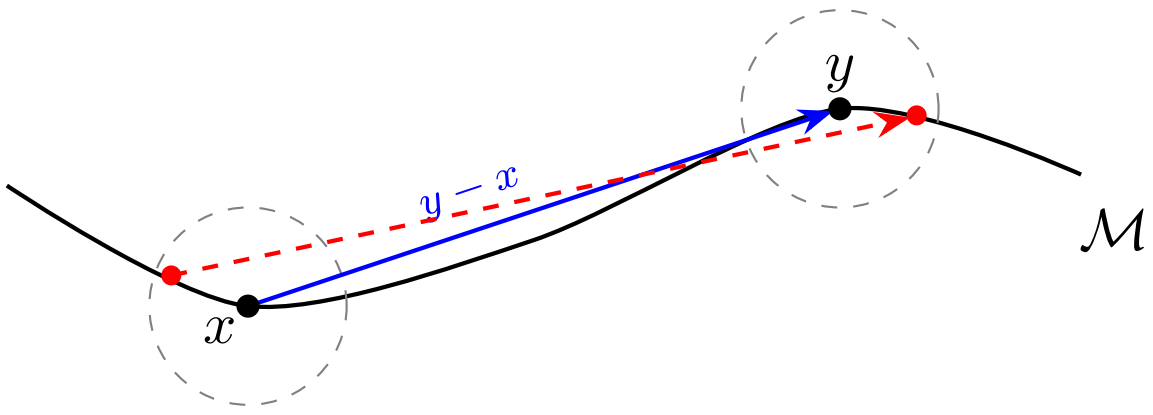

Now take a longer chord, $\|y-x\|>\eta\rsone/8$. Replace $x$ and $y$ by points of the $\eta^2\rsone/64$-net within $\eta^2\rsone/64$ of them. This changes
$y-x$ by at most $\eta^2\rsone/32<\|y-x\|$, so the new chord is nonzero. Two nonzero vectors at distance at most $\eta^2\rsone/32$ have directions at distance at most
twice that distance over the length of the first. So the direction moves by at most
\[
\frac{2\eta^2\rsone/32}{\eta\rsone/8}=\frac\eta2,\qquad\text{with at most }\VM^2(160/\eta^2)^{2d}\text{ balls}.
\]
Adding the two counts and taking logarithms gives the bound for $\Dir_{\mathcal{M}}$.

Replacing $x$ and $y$ by points of the $\eta\rsone/8$-net within $\eta\rsone/8$ of them changes $y-x$ by at most $\eta\rsone/4\le\eta$.
There are at most $\VM^2(20/\eta)^{2d}$ chords between net points. For $\Dir_{\mathcal{M}}$ the centers are unit tangent vectors, which need not lie in the set; centers
outside the set change the covering numbers by at most replacing $\eta$ with $2\eta$. The factor $2$ in the exponent $2d$ is absorbed by $C$, which gives
\[
\log\mathcal{N}\bigl(\mathcal{M}-\mathcal{M},\|\cdot\|,\eta\bigr)\le2\log\VM+2d\log\frac{20}\eta\le C\Bigl(\log\VM+d\log\frac e\eta\Bigr).\qedhere
\]
\end{proof}

\begin{remark}[Manifolds of positive reach]
\label{rem:positive-reach}
Lemma~\ref{lem:nfree-cover} holds, with $2C$ in place of $C$, for every compact manifold $\mathcal{M}\subset\R^N$ without boundary of positive reach; such manifolds are
exactly the $\mathcal C^{1,1}$ ones~\cite{lieutier2024positive}. Indeed, by~\cite[Theorem~1 and Remark~2]{kourimska2024free} there are $\mathcal C^\infty$ manifolds
$\mathcal{M}_k$ that converge to $\mathcal{M}$ in the $\mathcal C^1$ sense and have reach at least $\rch(\mathcal{M})$. They converge in Hausdorff distance, and their
volumes converge to $\vol(\mathcal{M})$, so $V_{\mathcal{M}_k}\le2\VM$ for large $k$.

Next we pass the covering to the limit. Every chord $y-x$ of $\mathcal{M}$ is a limit of chords $y_k-x_k$ of $\mathcal{M}_k$, and if $x\ne y$, its direction is the limit
of theirs. Cover $\Dir_{\mathcal{M}_k}$ (or $\mathcal{M}_k-\mathcal{M}_k$) by $n$ balls of radius $\eta$, with $n$ the bound of Lemma~\ref{lem:nfree-cover} for $2\VM$. Along a
subsequence the $n$ centers converge, and every limit point lies within $\eta$ of a limit center. So the limit set is covered by $n$ balls of radius $2\eta$:
for $2\eta\le1$, using $\log(2\VM)\le2\log\VM$ (as $\VM\ge e$) and $\log\frac e\eta\le2\log\frac e{2\eta}$,
\[
\log\mathcal{N}(\Dir_{\mathcal{M}},\|\cdot\|,2\eta)\le C\Bigl(\log(2\VM)+d\log\frac e\eta\Bigr)\le2C\Bigl(\log\VM+d\log\frac{e}{2\eta}\Bigr),
\]
and the same for $\mathcal{M}-\mathcal{M}$.
\end{remark}

\begin{proof}[Proof of Corollary~\ref{cor:manifolds}]
By scaling we may take $\sigma=1$, as explained at the start of this subsection. Lemma~\ref{lem:nfree-cover} and Remark~\ref{rem:positive-reach} give~\eqref{eq:hyp}
with $V=\VM$ and an absolute $C_0$, so Theorem~\ref{thm:intro_uniform} applies with
\[
X=\mathcal{M},\qquad V=\VM,\qquad C,\ C_\star\ \text{absolute}.\qedhere
\]
\end{proof}

%% file: sections/s5_optimality.tex
\section{Optimality and comparison with ball-based bounds}
\label{app:optimality}
We prove the lower bound of Theorem~\ref{thm:body-lower}, prove a second lower bound for polynomial tails, show that a finite first moment of $\mu$ is necessary, and work out the amplitude-decaying helix.

\subsection{The lower bound}

\begin{proof}[Proof of Theorem~\ref{thm:body-lower}]
We show that very short chords in a random tangent direction already have a large error. Rescale to $\sigma=1$, fix $p\in\mathcal{M}$ and an
orthonormal basis $e_1,\dots,e_d$ of the tangent space of $\mathcal{M}$ at $p$. The error of short chords at $p$ is governed by the random symmetric $d\times d$ matrix
$G$ with entries
\[
G_{jk}:=\sum_{i=1}^t\Bigl(\frac{s_i}{\Es}\langle g_i,e_j\rangle\langle g_i,e_k\rangle-\mathbf 1\{j=k\}\Bigr).
\]

Next we compute the limit of the relative error along a tangent direction. Let $u$ be a unit tangent vector at $p$, and let $q\to p$ along a curve in
$\mathcal{M}$ with velocity $u$. Then $(1-\cos(\sqrt{s_i}\langle g_i,q-p\rangle))/\|q-p\|^2\to s_i\langle g_i,u\rangle^2/2$, and $\hk{\|q-p\|}/\|q-p\|^2\to\Es/2$
(Lemma~\ref{lem:gsm-h}(v)). So, writing $\bar u$ for the coordinate vector of $u$,
\[
Z(q-p)\to\frac1t\sum_{i=1}^t\frac{s_i}{\Es}\langle g_i,u\rangle^2-1=\frac1t\,\bar u^{\top}G\,\bar u .
\]

A large operator norm of $G$ gives a large error. If $\|G\|_{\mathrm{op}}>\varepsilon t$, a unit eigenvector $u$ makes the limit exceed
$\varepsilon$ in absolute value. As $Z$ is continuous away from $0$, a nearby chord $q-p$ then has $|Z(q-p)|>\varepsilon$. It remains to show
\[
\Pr\bigl(\|G\|_{\mathrm{op}}>\varepsilon t\bigr)\ge\frac{(\mathbb{E}_{s\sim\mu}[s^2])^2}{860\,\mathbb{E}_{s\sim\mu}[s^4]}\qquad\text{when }t<\frac{d+1}{2\varepsilon^2}\cdot\frac{\mathbb{E}_{s\sim\mu}[s^2]}{(\Es)^2}.
\]

We first compute the mean of the squared Frobenius norm. Each entry is a sum of $t$ i.i.d.\ centered terms. Off the diagonal, a term is $s/\Es$
times a product of two independent standard Gaussians, with second moment $\mathbb{E}_{s\sim\mu}[s^2]/(\Es)^2$. On the diagonal, it is $s/\Es$ times a squared standard Gaussian
minus $1$, with second moment $3\mathbb{E}_{s\sim\mu}[s^2]/(\Es)^2-1\ge2\mathbb{E}_{s\sim\mu}[s^2]/(\Es)^2$. As $\mathbb{E}_{s\sim\mu}[s^2]\ge(\Es)^2$,
\[
\mathbb{E}\|G\|_F^2=t\Bigl(d(d-1)\frac{\mathbb{E}_{s\sim\mu}[s^2]}{(\Es)^2}+d\Bigl(3\frac{\mathbb{E}_{s\sim\mu}[s^2]}{(\Es)^2}-1\Bigr)\Bigr)\ge t\,d(d+1)\frac{\mathbb{E}_{s\sim\mu}[s^2]}{(\Es)^2}.
\]

Next we bound the fluctuations of $\|G\|_F^2$. A term has fourth moment $9\,\mathbb{E}_{s\sim\mu}[s^4]/(\Es)^4$ off the diagonal and at most
$8(105\,\mathbb{E}_{s\sim\mu}[s^4]/(\Es)^4+1)$ on it. For a sum of $t$ i.i.d.\ centered terms, the fourth moment is at most (the fourth moment of a term over the square of its
second moment, plus $3$) times the squared second moment of the sum. With $\mathbb{E}_{s\sim\mu}[s^4]\ge(\mathbb{E}_{s\sim\mu}[s^2])^2\ge(\Es)^4$, this factor is at most
$215\,\mathbb{E}_{s\sim\mu}[s^4]/(\mathbb{E}_{s\sim\mu}[s^2])^2$ for every entry. By the triangle inequality in $L^2$ over the $d^2$ entries,
\[
\bigl(\mathbb{E}\|G\|_F^4\bigr)^{1/2}\le\frac{\sqrt{215\,\mathbb{E}_{s\sim\mu}[s^4]}}{\mathbb{E}_{s\sim\mu}[s^2]}\,\mathbb{E}\|G\|_F^2 .
\]

Finally we apply the Paley--Zygmund inequality. It shows that $\|G\|_F^2\ge\frac12\mathbb{E}\|G\|_F^2$ with probability at least
$\frac14\cdot\frac{(\mathbb{E}_{s\sim\mu}[s^2])^2}{215\,\mathbb{E}_{s\sim\mu}[s^4]}=\frac{(\mathbb{E}_{s\sim\mu}[s^2])^2}{860\,\mathbb{E}_{s\sim\mu}[s^4]}$. On this event, as $\|G\|_{\mathrm{op}}^2\ge\|G\|_F^2/d$,
\[
\|G\|_{\mathrm{op}}^2\ge\frac{t(d+1)}2\cdot\frac{\mathbb{E}_{s\sim\mu}[s^2]}{(\Es)^2}>\varepsilon^2t^2\qquad\text{whenever }t<\frac{d+1}{2\varepsilon^2}\cdot\frac{\mathbb{E}_{s\sim\mu}[s^2]}{(\Es)^2}.\qedhere
\]
\end{proof}

\subsection{A lower bound for polynomial tails}
Theorem~\ref{thm:body-lower} needs a finite fourth moment. For polynomial tails a different argument works with a finite mean only: one exceptionally large scale among
$s_1,\dots,s_t$ already causes a large distortion in a single tangent space.

\begin{proposition}[Polynomial tails]
\label{prop:heavy-lower}
Let $\mu$ be a normalized mixing measure with $\Es<\infty$, and suppose that there are $c_0,r_0>0$ and $\nu>1$ with
\[
\Pr_{s\sim\mu}(s>r)\ge c_0\,r^{-\nu}\qquad\text{for all }r\ge r_0 .
\]
Let $\mathcal{M}\subset\R^N$ be a $d$-dimensional $\mathcal C^1$ submanifold with $d\ge1$, and let $\sigma>0$ and $\varepsilon\in(0,1)$. If $t<d$, the conclusion of
Theorem~\ref{thm:intro_uniform} on $\mathcal{M}$ always fails. If $t\ge d$, it fails with probability at least
\[
1-\exp\Bigl(-\kappa\,\frac{d^\nu}{t^{\nu-1}}\Bigr),
\]
where $\kappa>0$ depends only on $c_0,r_0,\nu$ and $\Es$. In particular, if it holds with probability at least $1-\delta$ for some $\delta\in(0,\frac12]$, then
\[
t\ge\Bigl(\frac{\kappa\,d^\nu}{2\delta}\Bigr)^{1/(\nu-1)} .
\]
\end{proposition}

\begin{proof}
We use the short chords at one point $p\in\mathcal{M}$, as in the proof of Theorem~\ref{thm:body-lower}. Rescale to $\sigma=1$, and let $h_i\in\R^d$ be the vector of
coordinates $\langle g_i,e_j\rangle$ of $g_i$ in an orthonormal basis $e_1,\dots,e_d$ of the tangent space at $p$. The vectors $h_i$ are independent standard Gaussian and
independent of the scales. By the limit computed there, which only uses $\Es<\infty$, the conclusion of Theorem~\ref{thm:intro_uniform} implies that all eigenvalues of
\[
B:=\frac1{t\,\Es}\sum_{i=1}^ts_i\,h_ih_i^{\top}\qquad\text{lie in }[1-\varepsilon,1+\varepsilon].
\]

If $t<d$, the matrix $B$ is singular, as its rank is at most $t$. Then $0$ is an eigenvalue, and the conclusion fails for every draw of the features. From now on let
\[
t\ge d .
\]

Next we show that one large scale is enough for failure. The terms of $B$ are positive semidefinite, so its largest eigenvalue is at least
$s_i\|h_i\|^2/(t\,\Es)$ for every $i$. Let $b:=\max\{4\,\Es,r_0\}$. If $s_i>bt/d$ and $\|h_i\|^2\ge d/2$ for some $i$, the largest eigenvalue of $B$ exceeds
\[
\frac{b}{2\,\Es}\ge2>1+\varepsilon .
\]

We now bound the probability of this event for one $i$. As $\mathbb{E}\|h_i\|^2=d$ and $\mathbb{E}\|h_i\|^4=d^2+2d$, the Paley--Zygmund inequality gives
$\Pr(\|h_i\|^2\ge d/2)\ge\frac{d}{4(d+2)}\ge\frac1{12}$. As $bt/d\ge r_0$, the tail assumption and independence give
\[
\Pr\Bigl(s_i>\frac{bt}d,\ \|h_i\|^2\ge\frac d2\Bigr)\ge\kappa\Bigl(\frac dt\Bigr)^\nu\qquad\text{with }\kappa:=\frac{c_0}{12\,b^\nu}.
\]

Finally we combine the $t$ independent features. The probability that none of them has this property is at most $(1-\kappa(d/t)^\nu)^t$, so the conclusion of
Theorem~\ref{thm:intro_uniform} holds with probability at most
\[
\Bigl(1-\kappa\Bigl(\frac dt\Bigr)^\nu\Bigr)^t\le\exp\Bigl(-\kappa\,\frac{d^\nu}{t^{\nu-1}}\Bigr).
\]
If this is at least $1-\delta$ with $\delta\le\frac12$, then $\kappa d^\nu/t^{\nu-1}\le-\log(1-\delta)\le2\delta$, which is the last claim.
\end{proof}

The proposition applies to every Mat\'ern kernel with smoothness $\nu>1$. Its mixing measure is inverse-gamma with shape $\nu$, with density proportional to
$s^{-\nu-1}e^{-\beta/s}$ for some $\beta>0$. For $s\ge\beta$ the exponential factor is at least $e^{-1}$, so $\Pr_{s\sim\mu}(s>r)\ge c_0r^{-\nu}$ for $r\ge\beta$, and
\[
t=\Omega_\nu\bigl(d^{\nu/(\nu-1)}\,\delta^{-1/(\nu-1)}\bigr)
\]
frequencies are necessary.

We compare with the tail term of Corollary~\ref{cor:families}(iv), which is of order
\[
\Bigl(\frac{\AX+\LX}{\varepsilon}\Bigr)^{\nu/(\nu-1)}\delta^{-1/(\nu-1)} .
\]
The power of $1/\delta$ is the same up to
logarithms, and so is the power of $d$ when $\log V=O(d)$ and $\varepsilon$ is fixed. So for standard RFF a polynomial cost in $1/\delta$ is unavoidable. The proposition does not settle the
dependence on $\varepsilon$ and $V$, and it does not apply to other sampling or weighting schemes.

\subsection{Necessity of a finite first moment}
\begin{proposition}[No relative error when $\mathbb{E}s=\infty$]
\label{prop:gsm-impossible}
Suppose $\Es=\infty$. Then for every $t\ge1$ and every realization of $s_1,\dots,s_t$ and $g_1,\dots,g_t$, $\|\phi(x)-\phi(y)\|^2/D_K(x,y)^2\to0$ as $y-x\to0$. Consequently, for any
submanifold $\mathcal{M}$ of dimension $d\ge1$ and any $\varepsilon<1$, no number $t$ of random features gives $|Z(\Delta)|\le\varepsilon$ for all
$\Delta\in(\mathcal{M}-\mathcal{M})\setminus\{0\}$, with any positive probability.
\end{proposition}

\begin{proof}
Rescale to $\sigma=1$. Since $1-\cos(\sqrt{s_i}\langle g_i,y-x\rangle)\le s_i\langle g_i,y-x\rangle^2/2$,
$\|\phi(x)-\phi(y)\|^2\le\frac1t\sum_is_i\langle g_i,y-x\rangle^2\le\bigl(\frac1t\sum_is_i\|g_i\|^2\bigr)\|y-x\|^2$, and $\frac1t\sum_is_i\|g_i\|^2<\infty$. By
Lemma~\ref{lem:gsm-h}(v), $\hk{\|y-x\|}/\|y-x\|^2\to\Es/2=\infty$. Hence
\[
\frac{\|\phi(x)-\phi(y)\|^2}{D_K(x,y)^2}\le\frac{\bigl(\frac1t\sum_is_i\|g_i\|^2\bigr)\|y-x\|^2}{2\,\hk{\|y-x\|}}\to0,
\]
and $\mathcal{M}-\mathcal{M}$ contains nonzero vectors of arbitrarily small norm when $d\ge1$.
\end{proof}

$\Es=\infty$ holds exactly when $K_\sigma(x,y)$ is not twice differentiable in $x-y$ at $0$, as for the Laplace kernel (Mat\'ern with $\nu=1/2$) and every Mat\'ern kernel
with $\nu\le1$: the kernel is not twice differentiable at the origin, while every finite RFF map is smooth. For one-dimensional kernels with a cusp,
Cheng et al.~\cite[Theorem~1.1]{cheng2023rff_kernel_distance} show that $\Omega(1/(\varepsilon^2\rho))$ features are needed for inputs whose minimal separation, relative to their diameter, is $\rho$;
Proposition~\ref{prop:gsm-impossible} is the continuum counterpart for all scale mixtures with $\Es=\infty$.

\subsection{The amplitude-decaying helix}
\label{app:amp-helix}
We prove the properties of the amplitude-decaying helix used in the introduction and in Example~\ref{ex:amp-helix}. For even $N$, let
$Z_N:=\bigl(\sum_{j=1}^{N/2}j^{-6}\bigr)^{1/2}$, so that $1\le Z_N\le\sqrt{\zeta(6)}$, and let $\mathcal{M}$ be the curve
\[
\gamma(\theta):=\frac{\bigl(j^{-3}\cos(j\theta),\,j^{-3}\sin(j\theta)\bigr)_{j=1}^{N/2}}{Z_N},\qquad 0\le\theta<2\pi .
\]

\smallskip\noindent $\|\gamma(\theta)\|^2=Z_N^{-2}\sum_{j=1}^{N/2}j^{-6}=1$, so $\mathcal{M}$ lies on the unit sphere and its diameter is at most $2$. The speed is
$\|\gamma'(\theta)\|=Z_N^{-1}\bigl(\sum_{j=1}^{N/2}j^{-4}\bigr)^{1/2}\le\sqrt{\zeta(4)}=\pi^2/\sqrt{90}$, so the length is at most $2\pi^3/\sqrt{90}$. The first pair of
coordinates, $(\cos\theta,\sin\theta)/Z_N$, determines $\theta$, so $\mathcal{M}$ is a simple closed curve and $d=1$.

\smallskip\noindent The functions $\cos(j\theta)$ and $\sin(j\theta)$, $j=1,\ldots,N/2$, are mutually orthogonal on $[0,2\pi)$, so they are linearly independent on $[0,2\pi)$; hence no nonzero
vector of $\R^N$ is orthogonal to all points of $\mathcal{M}$. Every coordinate has mean zero over $[0,2\pi)$, so the centroid of $\mathcal{M}$ is the origin and its affine
span equals its linear span, $\R^N$.

\smallskip\noindent The reach is bounded above and below by absolute constants, independently of $N$:
\[
\frac{4\sqrt6}{\pi^3\zeta(6)}\ \le\ \rch(\mathcal{M})\ \le\ 1 .
\]
For two points $x,y$ with shorter angular separation $\tau\in(0,\pi]$, the first coordinate pair gives
\[
\|y-x\|\ge \frac{2\sin(\tau/2)}{\sqrt{\sum_{j=1}^{N/2}j^{-6}}}
\ge \frac{2\tau}{\pi\sqrt{\zeta(6)}}.
\]
The norm of the second derivative is at most $\sqrt{\sum_{j=1}^{N/2}j^{-2}}\le\pi/\sqrt6$, so Taylor's theorem gives
$\operatorname{dist}(y-x,T_x\mathcal{M})\le\pi\tau^2/(2\sqrt6)$. If $z$ has two nearest points $x,y$, then $z-x\perp T_x\mathcal{M}$ and
$\|y-x\|^2=2\langle z-x,y-x\rangle\le\|z-x\|\,\pi\tau^2/\sqrt6$. Combining the bounds gives $\|z-x\|\ge4\sqrt6/(\pi^3\zeta(6))$. The origin is at distance $1$ from every
point of the curve, so $\rch(\mathcal{M})\le1$.

\smallskip\noindent Since the length is at most $2\pi^3/\sqrt{90}$ and the reach is at least $4\sqrt6/(\pi^3\zeta(6))$, at a fixed bandwidth $\sigma$ the normalized volume $\VM$ is bounded by a
constant depending only on $\sigma$, not on $N$.

%% file: sections/s7_applications.tex
\section{Applications}
\label{subsec:applications}
We prove the applications of Theorem~\ref{thm:intro_uniform}: persistent homology of kernel-weighted filtrations (Section~\ref{sec:approx-persistent-modules}), costs built from squared kernel distances (Section~\ref{app:pairwise-costs}) and the maximum mean discrepancy (Section~\ref{sec:mmd}).
Throughout, $X\subset\R^N$ is a compact set with chord entropy $(d,V,C_0)$ at scale $\sigma$, and $t$ satisfies~\eqref{eq:intro_sample_complexity}.
By Corollary~\ref{cor:manifolds}, a compact $d$-dimensional submanifold $\mathcal{M}$ of positive reach is an example, with $V=\VM$.
On the event of Theorem~\ref{thm:intro_uniform}, which has probability at least $1-\delta$,
\begin{equation}\label{eq:app-pairwise}
(1-\varepsilon)D_K(p,q)^2\le\|\phi(p)-\phi(q)\|_2^2\le(1+\varepsilon)D_K(p,q)^2\qquad\text{for all }p,q\in X.
\end{equation}

Kernel $k$-means~\cite{girolami2002mercer,dhillon2004kernel}, matching with kernel-distance costs and nearest-neighbor search all minimize a cost built from squared kernel distances.
Chen and Phillips~\cite{chen2017relative} observed that random features reduce such problems to their Euclidean versions.
The maximum mean discrepancy is treated separately in Section~\ref{sec:mmd}; its square is preserved up to an additive $4\varepsilon$ for all pairs of measures on $X$ at once.

\input{sections/s6_topology}

\subsection{Costs built from squared kernel distances}
\label{app:pairwise-costs}
A \emph{pairwise cost} on a finite set $P\subset X$ is given by weights $c=(c_{pq})_{p,q\in P}$ with $c_{pq}\ge0$. For a map $f$ into a Hilbert space, its value is
\[
\operatorname{cost}_f(c):=\sum_{p,q\in P}c_{pq}\,\|f(p)-f(q)\|^2 .
\]
We write $\operatorname{cost}_K(c)$ for $f=\psi$, so that $\|\psi(p)-\psi(q)\|=D_K(p,q)$.

\begin{lemma}[Pairwise costs]
\label{lem:pairwise-costs}
Let $0<\varepsilon<1$ and assume~\eqref{eq:app-pairwise}. Then every pairwise cost $c$ on every finite $P\subset X$ satisfies
\[
(1-\varepsilon)\operatorname{cost}_K(c)\le\operatorname{cost}_\phi(c)\le(1+\varepsilon)\operatorname{cost}_K(c).
\]
Let $\mathcal{C}$ be a family of pairwise costs, and let $\widehat c\in\mathcal{C}$ satisfy $\operatorname{cost}_\phi(\widehat c)\le\gamma\min_{c\in\mathcal{C}}\operatorname{cost}_\phi(c)$ with $\gamma\ge1$. Then
\[
\operatorname{cost}_K(\widehat c)\le\gamma\,\frac{1+\varepsilon}{1-\varepsilon}\,\min_{c\in\mathcal{C}}\operatorname{cost}_K(c).
\]
\end{lemma}

\begin{proof}
The first claim follows by multiplying~\eqref{eq:app-pairwise} by $c_{pq}\ge0$ and summing over $p,q\in P$.
For the second, apply the first claim to $\widehat c$ and to every $c\in\mathcal{C}$:
\[
\operatorname{cost}_K(\widehat c)\le\frac{\operatorname{cost}_\phi(\widehat c)}{1-\varepsilon}\le\frac{\gamma}{1-\varepsilon}\min_{c\in\mathcal{C}}\operatorname{cost}_\phi(c)\le\gamma\,\frac{1+\varepsilon}{1-\varepsilon}\min_{c\in\mathcal{C}}\operatorname{cost}_K(c).\qedhere
\]
\end{proof}

\begin{corollary}[$k$-means, matching, nearest neighbor]
\label{cor:pairwise-apps}
Let $0<\varepsilon<1/2$. With probability at least $1-\delta$, the following hold for every finite $P\subset X$ at once. Here $\gamma\ge1$ is the approximation factor of the Euclidean algorithm run on the image under $\phi$.
\begin{enumerate}[label=(\roman*)]
\item For kernel $k$-means and a partition $\Pi=\{S_1,\dots,S_k\}$ of $P$, let $\operatorname{cost}_f(\Pi):=\sum_{j}\sum_{p\in S_j}\|f(p)-\frac1{|S_j|}\sum_{q\in S_j}f(q)\|^2$. Then $(1-\varepsilon)\operatorname{cost}_\psi(\Pi)\le\operatorname{cost}_\phi(\Pi)\le(1+\varepsilon)\operatorname{cost}_\psi(\Pi)$ for every $\Pi$. A $\gamma$-approximate partition for $\phi$ is $\gamma\frac{1+\varepsilon}{1-\varepsilon}$-approximate for $\psi$.
\item For matching, let $P=\{x_1,\dots,x_n\}\cup\{y_1,\dots,y_n\}$; for a permutation $\pi$, let $C_f(\pi):=\sum_{i}\|f(x_i)-f(y_{\pi(i)})\|^2$. Then $(1-\varepsilon)C_\psi(\pi)\le C_\phi(\pi)\le(1+\varepsilon)C_\psi(\pi)$ for every $\pi$. A $\gamma$-approximate matching for $\phi$ is $\gamma\frac{1+\varepsilon}{1-\varepsilon}$-approximate for $\psi$.
\item For nearest-neighbor search and $q\in X$, the Euclidean nearest neighbor $\widehat p$ of $\phi(q)$ in $\phi(P)$ satisfies
\[
D_K(\widehat p,q)\le\sqrt{\frac{1+\varepsilon}{1-\varepsilon}}\,\min_{p\in P}D_K(p,q)=(1+O(\varepsilon))\min_{p\in P}D_K(p,q).
\]
\end{enumerate}
\end{corollary}

\begin{proof}
Each cost is a pairwise cost, so Lemma~\ref{lem:pairwise-costs} applies on the event~\eqref{eq:app-pairwise}.
For (i), the variance identity $\sum_{p\in S}\|f(p)-\mu_S\|^2=\frac1{2|S|}\sum_{p,q\in S}\|f(p)-f(q)\|^2$ in any Hilbert space gives the weights $c_{pq}=\frac1{2|S_j|}$ for $p,q\in S_j$; the family $\mathcal{C}$ is the set of partitions.
For (ii), the weights are $c_{x_iy_{\pi(i)}}=1$; the family is the set of permutations.
For (iii), the weights are $c_{pq}=1$ for one $p\in P$ and the given $q$, with $\gamma=1$; the family is indexed by $p\in P$. Taking square roots in the lemma gives the display, as
\[
\sqrt{\tfrac{1+\varepsilon}{1-\varepsilon}}=1+O(\varepsilon)\qquad\text{for }\varepsilon<\tfrac12 .\qedhere
\]
\end{proof}

\subsection{Maximum mean discrepancy}
\label{sec:mmd}

The RFF embedding preserves the squared maximum mean discrepancy between all pairs of probability measures on $X$ at once.

For probability measures $\nu_1,\nu_2$ on $X$, the maximum mean discrepancy~\cite{gretton2012kernel,smola2007hilbert} is the distance between their
kernel mean embeddings, $\operatorname{MMD}_{K_\sigma}(\nu_1,\nu_2):=\|\mathbb{E}_{\xi\sim\nu_1}\psi(\xi)-\mathbb{E}_{\zeta\sim\nu_2}\psi(\zeta)\|_{\mathcal{H}}$, with $\psi$ the
canonical feature map of $K_\sigma$. Expanding the square,
\begin{equation}
\label{eq:mmd-kernel-expectation}
\operatorname{MMD}_K^2(\nu_1,\nu_2)=\mathbb{E}[K(\xi,\xi')]+\mathbb{E}[K(\zeta,\zeta')]-2\,\mathbb{E}[K(\xi,\zeta)],
\end{equation}
with $\xi,\xi'\sim \nu_1$ and $\zeta,\zeta'\sim \nu_2$ independent. For the kernel $\langle\phi(x),\phi(y)\rangle$, linearity gives
$\operatorname{MMD}_{\phi}^2(\nu_1,\nu_2)=\|\mathbb{E}_{\xi\sim\nu_1}\phi(\xi)-\mathbb{E}_{\zeta\sim\nu_2}\phi(\zeta)\|_2^2$.

The next corollary states that a uniform bound on kernel values gives a uniform additive bound on the squared MMD.

\begin{corollary}[Uniform preservation of MMD on a manifold]
\label{cor:mmd-preservation}
Assume the setting of \additivename~\ref{thm:additive_uniform}, and let $\phi$ be the
corresponding RFF map. In particular, suppose that with probability at
least $1-\delta$,
\begin{equation}
\label{eq:uniform-kernel-mmd}
\sup_{x,y\in X}
\left|
K_\sigma(x,y)-\langle\phi(x),\phi(y)\rangle
\right|
\leq \varepsilon.
\end{equation}
Then, on the same event, simultaneously for every pair of Borel probability
measures $\nu_1,\nu_2$ supported on $X$,
 $\bigl|\operatorname{MMD}_{K_\sigma}^{2}(\nu_1,\nu_2)-\|\mathbb{E}_{\xi\sim\nu_1}\phi(\xi)-\mathbb{E}_{\zeta\sim\nu_2}\phi(\zeta)\|_2^2\bigr|\le4\varepsilon$, that is, $\bigl|\operatorname{MMD}_{K_\sigma}^{2}(\nu_1,\nu_2)-\operatorname{MMD}_{\phi}^{2}(\nu_1,\nu_2)\bigr|\le4\varepsilon$. In particular, $\operatorname{MMD}_{K_\sigma}^{2}(\nu_1,\nu_2)>4\varepsilon$ implies $\mathbb{E}_{\xi\sim\nu_1}\phi(\xi)\neq\mathbb{E}_{\zeta\sim\nu_2}\phi(\zeta)$.
Thus any pair of distributions  having squared MMD separation larger
than $4\varepsilon$ remains distinguishable after the manifold RFF
embedding.
\end{corollary}

\begin{proof}

We write the difference of the two squared MMDs as a combination of expectations of the kernel error, and bound each by $\varepsilon$.

 We first bound the difference of the two squared MMDs by $4\varepsilon$.   On the event~\eqref{eq:uniform-kernel-mmd}, the kernel error $\langle\phi(x),\phi(y)\rangle-K_\sigma(x,y)$ is at most $\varepsilon$ in absolute value on $X\times X$. By~\eqref{eq:mmd-kernel-expectation}, $\operatorname{MMD}_{\phi}^{2}(\nu_1,\nu_2)-\operatorname{MMD}_{K_\sigma}^{2}(\nu_1,\nu_2)$ is the expectation of this error under $\nu_1\otimes\nu_1$, plus that under $\nu_2\otimes\nu_2$, minus twice that under $\nu_1\otimes\nu_2$, which is at most $\varepsilon+\varepsilon+2\varepsilon=4\varepsilon$ in absolute value. By linearity of expectation, $\operatorname{MMD}_{\phi}^{2}(\nu_1,\nu_2)=\|\mathbb{E}_{\xi\sim\nu_1}\phi(\xi)-\mathbb{E}_{\zeta\sim\nu_2}\phi(\zeta)\|_2^2$, and the separation statement follows.
Since the event~\eqref{eq:uniform-kernel-mmd} is uniform over all
$x,y\in X$, it is independent of the particular choice of $\nu_1$ and $\nu_2$.
Hence the conclusion holds simultaneously for all probability measures
supported on $X$.
\end{proof}

For samples $Q_1,Q_2\subset X$ of sizes $n_1$ and $n_2$, the empirical means $\widehat\mu_1=\frac1{n_1}\sum_{x\in Q_1}\phi(x)$ and $\widehat\mu_2=\frac1{n_2}\sum_{y\in Q_2}\phi(y)$ cost $O((n_1+n_2)t)$ operations once the
features are computed ($O((n_1+n_2)Nt)$ including the features), instead of $O((n_1+n_2)^2)$ kernel evaluations, and a dataset
summarized by its mean vector can be compared with any other in $O(t)$ time. The number of features is that of
\additivename~\ref{thm:additive_uniform}, which depends on the geometry of $X$ rather than on the ambient dimension.

%% file: sections/s6_topology.tex
\subsection{Topological inference: weighted \v{C}ech and Rips filtrations}
\label{sec:approx-persistent-modules}
We prove Theorem~\ref{thm:intro_interleaving}. The filtrations depend on the kernel weights as well as on the distances. We first bound the weights away from
zero, then show that the RFF image preserves them up to a relative error, and combine this with Theorem~\ref{thm:intro_uniform}. Recall that $\|\psi(x)\|=1$,
$\mu_P=\frac1{|P|}\sum_{y\in P}\psi(y)$ and $w(p)=-\|\psi(p)-\mu_P\|^2$ (Definition~\ref{def:kernel-weights-avg}).

\begin{lemma}[Lower bound on kernel weights]
\label{lem:kernel-weight-lower}
For any finite set $P\subset\mathbb{R}^N$ with at least two distinct points and every $p\in P$,
\[
|w(p)|\;\ge\;(1-\|\mu_P\|)^2\;\ge\;\frac14\Biggl(\Bigl(1-\mathbb{E}_s e^{-s\diam(P)^2/(2\sigma^2)}\Bigr)\frac{\mathbb{E}\bigl[\|x-y\|^2\bigr]}{\diam(P)^2}\Biggr)^{2}>0,
\]
where the expectation $\mathbb{E}\|x-y\|^2$ is over $x,y\in P$ chosen uniformly at random.
\end{lemma}

\begin{proof}
We bound $|w(p)|$ below by $(1-\|\mu_P\|)^2$, and then bound $\|\mu_P\|$ away from $1$ by convexity. Expanding,
$\|\psi(p)-\mu_P\|^2=1+\|\mu_P\|^2-2\langle\psi(p),\mu_P\rangle\ge(1-\|\mu_P\|)^2$, by Cauchy--Schwarz. Next,
\[
\|\mu_P\|^2=\mathbb{E}_{x,y\in P}K_\sigma(x,y)=\mathbb{E}_{x,y\in P}\,\mathbb{E}_s e^{-s\|x-y\|^2/(2\sigma^2)} .
\]
The function $v\mapsto\mathbb{E}_se^{-sv/(2\sigma^2)}$ is convex on $[0,\infty)$, as a mixture of convex functions, and equals $1$ at $v=0$, so on
$[0,\diam(P)^2]$ it lies below its secant line, and
\[
\|\mu_P\|^2\le1-\Bigl(1-\mathbb{E}_se^{-s\diam(P)^2/(2\sigma^2)}\Bigr)\frac{\mathbb{E}\bigl[\|x-y\|^2\bigr]}{\diam(P)^2}.
\]
Since $1-\|\mu_P\|\ge(1-\|\mu_P\|^2)/2$, the two inequalities give the claim.
\end{proof}

The weight of a point and the weight of its image are close in a relative sense, since the pairwise distances are approximated and the kernel weights are bounded away
from zero.

\begin{lemma}[Stability of kernel weights]
\label{lem:stability-kernel-weights}
Let $P$ be a set of at least two distinct points and $p\in P$, and assume that
$(1-\varepsilon)D_K(x,y)^2\le\|\phi(x)-\phi(y)\|^2\le(1+\varepsilon)D_K(x,y)^2$ for all $x,y\in P$. Then
\[
1-\varepsilon\,\frac{3+\|\mu_P\|}{1-\|\mu_P\|}\;\le\;\frac{\widehat{w}(p)}{w(p)}\;\le\;1+\varepsilon\,\frac{3+\|\mu_P\|}{1-\|\mu_P\|},\qquad
\frac{3+\|\mu_P\|}{1-\|\mu_P\|}\le\frac{3}{(1-\|\mu_P\|)^2}.
\]
\end{lemma}

\begin{proof}
By Definition~\ref{def:kernel-weights-avg},
\[
-w(p)=\frac{1}{|P|}\sum_{y\in P}D_K(p,y)^2-\frac{1}{2|P|^2}\sum_{x,y\in P}D_K(x,y)^2,
\]
and $-\widehat w(p)$ is the same difference of averages with $\|\phi(\cdot)-\phi(\cdot)\|^2$ in place of $D_K(\cdot,\cdot)^2$. Each of the two averages is preserved up to a
factor in $[1-\varepsilon,1+\varepsilon]$, so $|\widehat w(p)-w(p)|$ is at most $\varepsilon$ times their sum, and
\[
\Bigl|\frac{\widehat w(p)}{w(p)}-1\Bigr|\le\varepsilon\,\frac{\frac{1}{|P|}\sum_{y\in P}D_K(p,y)^2+\frac{1}{2|P|^2}\sum_{x,y\in P}D_K(x,y)^2}{-w(p)} .
\]
Since $D_K^2=2(1-K_\sigma)$, the first average equals $2(1-\langle\psi(p),\mu_P\rangle)$ and the second equals $1-\|\mu_P\|^2$, so their sum is
$-w(p)+2(1-\|\mu_P\|^2)$. By Cauchy--Schwarz, $-w(p)\ge(1-\|\mu_P\|)^2>0$ (Lemma~\ref{lem:kernel-weight-lower}; $\|\mu_P\|<1$ because $P$ has two distinct points), so the
ratio is at most
\[
1+\frac{2(1-\|\mu_P\|^2)}{(1-\|\mu_P\|)^2}=1+\frac{2(1+\|\mu_P\|)}{1-\|\mu_P\|}=\frac{3+\|\mu_P\|}{1-\|\mu_P\|};
\]
finally $(3+\|\mu_P\|)(1-\|\mu_P\|)\le3$.
\end{proof}

\begin{remark}[Limit of the proof]
\label{rem:cP-gap}
The ratio in the proof can be close to~$3$, so $2/(1-\|\mu_P\|)^2$ cannot be obtained from this ratio bound in place of $(3+\|\mu_P\|)/(1-\|\mu_P\|)$: if the points of $P$ are far apart, so that
$K_\sigma(x,y)\approx0$ for $x\ne y$, then for $p\in P$ we have $\langle\psi(p),\mu_P\rangle\approx\|\mu_P\|^2\approx1/|P|$, $-w(p)\approx1-1/|P|$, and the sum of the two
averages is about $3-3/|P|$, so the ratio is about $3$, while $2/(1-\|\mu_P\|)^2\approx2$ for large $|P|$. This does not rule out a better constant for actual RFF maps.
\end{remark}

We now combine the stability of the weights with the Simplex Distortion Lemma~\cite{boissonnat2024euclidean} to prove Theorem~\ref{thm:intro_interleaving}.

\begin{proof}[Proof of Theorem~\ref{thm:intro_interleaving}]
Nothing below uses $\sigma=1$.

By Theorem~\ref{thm:intro_uniform}, with probability at least $1-\delta$,
$(1-\varepsilon)D_K(p,q)^2\le\|\phi(p)-\phi(q)\|^2\le(1+\varepsilon)D_K(p,q)^2$ for all $p,q\in X$.

On this event, Lemma~\ref{lem:stability-kernel-weights} applies to every $p\in P$, so the nonnegative weight terms $-w(p)$ and $-\widehat w(p)$
differ by a factor in $\bigl[1-\varepsilon\frac{3+\|\mu_P\|}{1-\|\mu_P\|},\,1+\varepsilon\frac{3+\|\mu_P\|}{1-\|\mu_P\|}\bigr]$, and so do the squared distances, since
$\frac{3+\|\mu_P\|}{1-\|\mu_P\|}\ge3$. No further probability is lost: the weights are functions of the pairwise distances.

For a weighted simplex $\widehat S=\{(\psi(p_j),w(p_j))\}$, the minimax theorem (the function
$(x,\theta)\mapsto\sum_j\theta_j(\|x-\psi(p_j)\|^2-w(p_j))$ is convex in $x$ and linear in the probability vector $\theta$) gives
\[
\mathrm{rad}^2(\widehat S)=\min_x\max_j\bigl(\|x-\psi(p_j)\|^2-w(p_j)\bigr)
=\max_{\theta_j\ge0,\ \sum_j\theta_j=1}\Bigl(\frac12\sum_{j,k}\theta_j\theta_kD_K(p_j,p_k)^2-\sum_j\theta_jw(p_j)\Bigr),
\]
the inner minimum being attained at $x=\sum_j\theta_j\psi(p_j)$. The same formula holds in $\mathbb{R}^{2t}$ with $\|\phi(p_j)-\phi(p_k)\|^2$ and $\widehat w(p_j)$. Every term
is nonnegative and is distorted by a factor in the interval above, so for every weighted simplex
\[
\Bigl(1-\varepsilon\frac{3+\|\mu_P\|}{1-\|\mu_P\|}\Bigr)\mathrm{rad}^2(\widehat{S})\le\mathrm{rad}^2\bigl(\phi(\widehat{S})\bigr)\le\Bigl(1+\varepsilon\frac{3+\|\mu_P\|}{1-\|\mu_P\|}\Bigr)\mathrm{rad}^2(\widehat{S})
\]
(this is the Simplex Distortion Lemma of~\cite{boissonnat2024euclidean}). Since a simplex enters $\check C_\alpha$ when its radius is at most $\alpha$, and
$\sqrt{1+v}\le1+v$ and $1/\sqrt{1-v}\le1+v$ for $0\le v\le1/2$ (as $(1+v)^2(1-v)\ge1$ there), the hypothesis $\varepsilon\frac{3+\|\mu_P\|}{1-\|\mu_P\|}\le\frac12$ gives
\[
\check{C}_{\alpha}(\widehat{P})\subseteq\check{C}_{(1+\varepsilon\frac{3+\|\mu_P\|}{1-\|\mu_P\|})\alpha}\bigl(\widehat{\phi(P)}\bigr),\qquad
\check{C}_{\alpha}\bigl(\widehat{\phi(P)}\bigr)\subseteq\check{C}_{(1+\varepsilon\frac{3+\|\mu_P\|}{1-\|\mu_P\|})\alpha}(\widehat{P}),
\]
that is, the weighted \v{C}ech filtrations are $\bigl(1\pm\varepsilon\frac{3+\|\mu_P\|}{1-\|\mu_P\|}\bigr)$-interleaved.

$VR_\alpha(\widehat P)$ is the flag complex of the $1$-skeleton of $\check C_\alpha(\widehat P)$: it contains a simplex exactly when it
contains all its vertices and edges, and a vertex or an edge belongs to it exactly when its weighted radius is at most $\alpha$; likewise in $\R^{2t}$. The radius bound
applies in particular to vertices and edges, and a flag complex is determined by its $1$-skeleton and grows with it, so the same inclusions hold for the weighted Rips
filtrations. Only the event of Theorem~\ref{thm:intro_uniform} is used, so the probability is at least $1-\delta$.
\end{proof}

%% file: sections/s8_conclusion.tex
\section{Conclusion}
\label{subsec:discussion}
We summarize the results and list open problems.
Random Fourier features preserve all kernel distances of a Gaussian scale mixture on a compact set with small chord entropy.
The number of frequencies is $O(\mathbb{E}_{s\sim\mu}[s^4]\,\varepsilon^{-2}(d+\log(V/\delta)))$ plus a range term governed by a cap on the scales, which can dominate for heavy tails.
Compact manifolds of positive reach are the main example, with $V=\VM$.
This is a nonlinear counterpart of the intrinsic-dimension bounds for random linear projections of manifolds.

 With truncated moments the same proof needs only $\mathbb{E}_{s\sim\mu}[s]<\infty$, and this is also necessary.
So a finite number of features preserves all kernel distances with relative error exactly when
\[
\mathbb{E}_{s\sim\mu}[s]<\infty.
\]
The proof extends to anisotropic kernels.

For polynomial tails, a polynomial dependence on $1/\delta$ is necessary (Proposition~\ref{prop:heavy-lower}). We leave open the optimal dependence on $\varepsilon$
and $V$ in this case. Other open directions are kernels that are not scale mixtures, such as non-radial shift-invariant kernels, and data that lie only near~$\mathcal{M}$.